\PassOptionsToPackage{table}{xcolor}
\documentclass{article} \usepackage{iclr2027_conference,times}
 
\makeatletter
\newcommand{\affiliation}[1]{\g@addto@macro\@author{\\[5pt]{\normalfont #1}}}
\makeatother
 
\usepackage{amsmath,amsfonts,bm}

\def\eqref#1{equation~\ref{#1}}

\def\1{\bm{1}}

\DeclareMathAlphabet{\mathsfit}{\encodingdefault}{\sfdefault}{m}{sl}
\SetMathAlphabet{\mathsfit}{bold}{\encodingdefault}{\sfdefault}{bx}{n}

\usepackage{hyperref}
\usepackage{url}
\usepackage{graphicx} 
\usepackage{calligra}
\usepackage[T1]{fontenc}
\usepackage{wrapfig}
\usepackage{caption}
\usepackage{booktabs}
\usepackage{multirow}
\usepackage{graphicx}
\usepackage[table]{xcolor}
\usepackage{pifont}
\usepackage{booktabs,multirow,graphicx}
\usepackage[table]{xcolor}
\usepackage{makecell}
\usepackage{xcolor}
\newcommand{\rev}[1]{\textcolor{black}{#1}}

\definecolor{checkgreen}{HTML}{169B52}
\definecolor{crossred}{HTML}{E3222B}
\definecolor{oursbg}{HTML}{F2EFFF}

\newcommand{\cmark}{\textcolor{checkgreen}{\ding{51}}}
\newcommand{\xmark}{\textcolor{crossred}{\ding{55}}}

\title{\mbox{\raisebox{-0.2\height}{\includegraphics[height=1.5em]{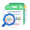}}

    \scalebox{1.25}{{\fontfamily{qzc}\fontseries{m}\fontshape{it}\selectfont FineRich:}}} Towards Holistic Fine-Grained Text-Rich Image Understanding
  via Versatile HTML-Based Synthesis}

\author{Beibei Zhang$^{1,2*}$, Zongyi Li$^{1,3\dagger}$, Jun Lan$^{1\dagger}$, Zhiheng Li$^{4}$, Huijia Zhu$^1$, Weiqiang Wang$^1$\\
\textsuperscript{1} Ant Group\\
\textsuperscript{2} State Key Laboratory for Novel Software Technology, Nanjing University\\
\textsuperscript{3} Zhejiang University\\
\textsuperscript{4} Institute of Automation, Chinese Academy of Sciences\\
}

\iclrfinalcopy \begin{document}
\newlength{\FRSavedTextFloatSep}
\newlength{\FRSavedDblTextFloatSep}
\newlength{\FRSavedInTextSep}
\setlength{\FRSavedTextFloatSep}{\textfloatsep}
\setlength{\FRSavedDblTextFloatSep}{\dbltextfloatsep}
\setlength{\FRSavedInTextSep}{\intextsep}
\setlength{\textfloatsep}{8pt plus 2pt minus 2pt}
\setlength{\dbltextfloatsep}{8pt plus 2pt minus 2pt}
\setlength{\intextsep}{6pt plus 2pt minus 2pt}
\captionsetup{skip=6pt}
\maketitle
\vspace{-0.7cm}

\def\thefootnote{*}\footnotetext{This work was done during the first author's internship at Ant Group. $^\dagger$Corresponding authors.\\
\hspace*{1.8em}Contact: zhangbb@smail.nju.edu.cn, lizongyi.lzy@antgroup.com, yelan.lj@antgroup.com}
\def\thefootnote{\arabic{footnote}}

\begin{figure}[h!]
   \centering 
    \includegraphics[width=0.88\textwidth]{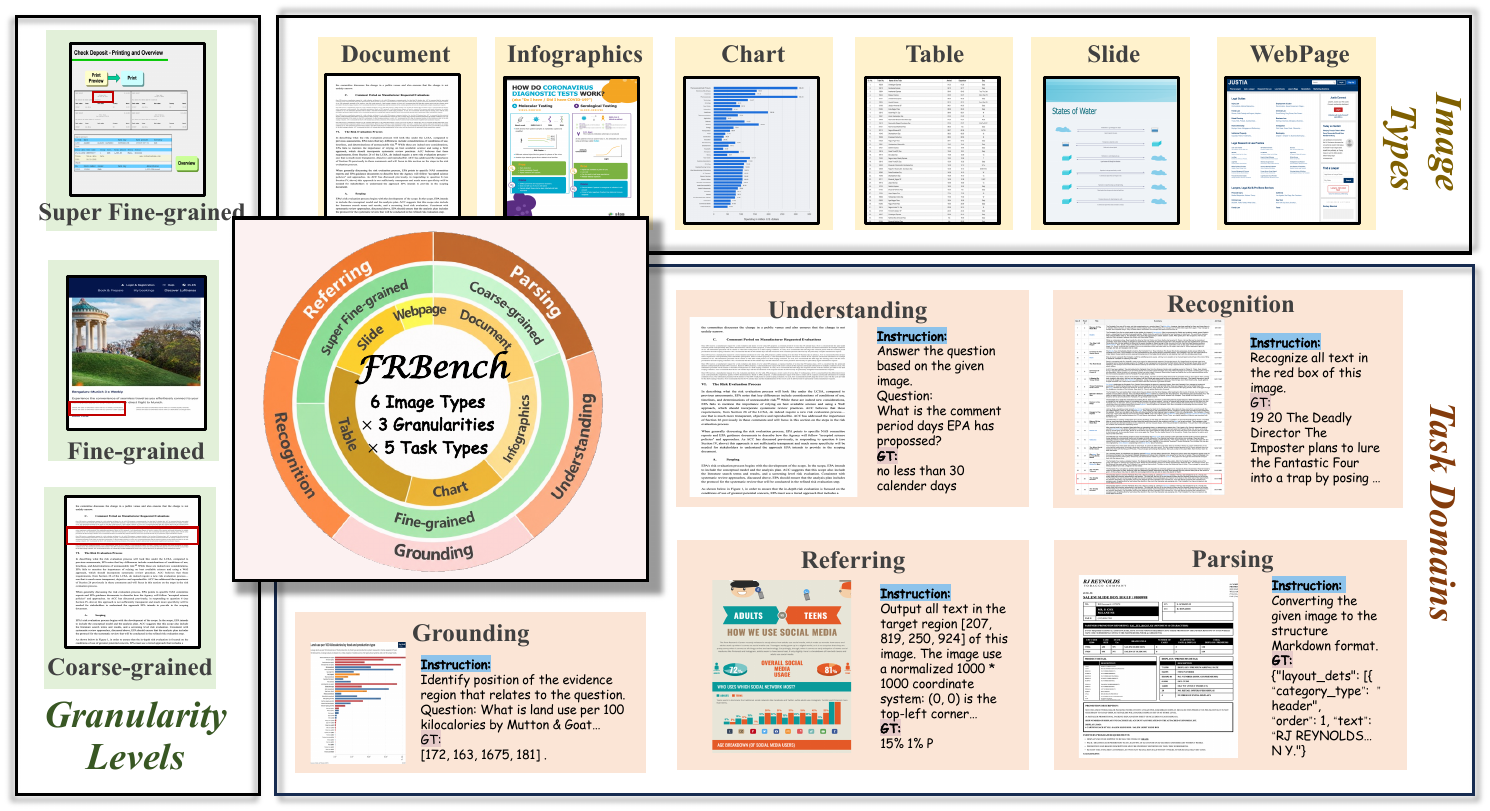}
   \caption{Overview of our FRBench, which is a holistic fine-grained text-rich image understanding benchmark across six text-rich image types, three granularity levels, and five task domains for fine-grained regions, covering all 90 <image, granularity, task> combinations. }
 \label{fig:frbench}
 \end{figure}

\begin{abstract}

Fine-grained Text-rich Image Understanding (Fine-grained TIU) is challenging for multimodal large language models (MLLMs) to accurately perceive and understand textual details from their long visual contexts. 
However, existing benchmarks remain limited in scope and cannot comprehensively evaluate these capabilities. 
In this paper, we introduce FRBench, a holistic benchmark that systematically covers all 90 combinations of six image types, three granularity levels, and five task domains, enabling a thorough evaluation for fine-grained TIU. 
To construct high-quality data, we develop a versatile HTML-based synthesis pipeline that renders diverse text-rich images and derives source-traceable TIU annotations. 
Specifically, we convert source images into HTML and edit evidence region related to the query to increase local information density.
Using this pipeline, we further automatically build a 34K training set and propose FineRich, a novel two-stage training method for fine-grained TIU, which includes: 1) a \rev{prefix-guided} region-to-image OPSD stage that first strengthens basic fine-grained text recognition; and 2) a multi-task GRPO training stage further specializes the model across diverse TIU tasks. 
Experiments show that FineRich achieves leading performance on FRBench while improving performance on other fine-grained TIU and general OCR benchmarks, demonstrating strong fine-grained capabilities and remarkable generalization.
Our code is available at https://github.com/inclusionAI/FineRich.

\end{abstract}

\begin{table*}[b]
   \centering
   \renewcommand{\arraystretch}{1.2}
   \setlength{\tabcolsep}{5pt}
 
   \resizebox{\textwidth}{!}{\begin{tabular}{@{}l*{15}{c}@{}}
   \toprule[1pt]
   \multirow{2}{*}{\textbf{Benchmark}}
   & \multicolumn{6}{c}{\textbf{Image Type}}
   & \multicolumn{5}{c}{\textbf{Task Type}}
   & \multirow{2}{*}{\textbf{\shortstack{Multi\\Granularity}}}
   & \multirow{2}{*}{\textbf{\shortstack{All\\Combination}}}
   & \multirow{2}{*}{\textbf{\shortstack{Region\\Area\\Ratio}}}
   & \multirow{2}{*}{\textbf{\shortstack{Region\\Annotation}}}\\
   \cmidrule(lr){2-7}\cmidrule(lr){8-12}
 
   & \textbf{Document} & \textbf{Infographics} & \textbf{Chart} & \textbf{Table} & \textbf{Slide} & \textbf{WebPage}
   & \textbf{Understanding} & \textbf{Grounding} & \textbf{Recognition} & \textbf{Referring} & \textbf{Parsing}
   & & & & \\
   \midrule
   OmniDocBench~\cite{ouyang2025omnidocbench}
   & \cmark & \xmark & \xmark  & \cmark  & \cmark & \xmark 
   & \xmark & \xmark & \xmark & \xmark & \cmark
   & \xmark & \xmark & - & Manual + Auto \\

   PureDocBench~\cite{li2026puredocbench}
   & \cmark & \xmark & \xmark  & \cmark  & \cmark & \xmark 
   & \xmark & \xmark & \xmark & \xmark & \cmark
   & \xmark & \xmark & - & Auto \\

   TIU-Bench~\cite{zhang2025tiubench}
   & \cmark & \xmark & \cmark  & \cmark  & \xmark & \cmark 
   & \cmark & \xmark & \xmark & \cmark & \xmark
   & \xmark & \xmark & - & Manual + Auto \\

   Fox~\cite{liu2024fox}
   & \cmark & \xmark & \xmark & \xmark & \xmark & \xmark
   & \cmark & \xmark & \cmark & \xmark & \xmark
   & \xmark & \xmark & 7.17\% & Auto \\

   OCRBench v2~\cite{fu2025ocrbenchv2}
   & \cmark & \cmark & \cmark & \cmark & \cmark & \cmark
   & \cmark & \cmark & \xmark & \cmark & \cmark
   & \xmark & \xmark & 4.46\% & Manual \\

   DOGR~\cite{zhou2025dogr}
   & \cmark & \xmark & \cmark & \xmark & \xmark & \xmark
   & \cmark & \cmark & \xmark & \cmark & \xmark
   & \xmark & \xmark & 1.52\% & Auto \\
 
   VisualWebBench~\cite{liu2024visualwebbench}
   & \xmark & \xmark & \xmark & \xmark & \xmark & \cmark
   & \cmark & \cmark & \cmark & \xmark & \xmark
   & \xmark & \xmark & 1.43\% & Manual + Auto \\
 
   MMDocBench~\cite{zhu2026mmdocbench}
   & \cmark & \cmark & \cmark & \cmark & \xmark & \xmark
   & \cmark & \cmark & \cmark & \xmark & \xmark
   & \xmark & \xmark & 1.78\% & Manual + Auto \\
 
   \midrule
   \rowcolor{oursbg}
   \textbf{FRBench}
   & \cmark & \cmark & \cmark & \cmark & \cmark & \cmark
   & \cmark & \cmark & \cmark & \cmark & \cmark
   & \cmark & \cmark & \textbf{1.15\%} & Auto \\
 
   \bottomrule[1pt]
   \end{tabular}}
   \caption{Comparison between FRBench and other TIU benchmarks. Here, \textbf{Multi-Granularity} refers to distinguish different ranges of region sizes,  \textbf{All Combination} means coverage of all <image, task, granularity> combinations, \textbf{Region Area Ratio} is calculated by the average ratio of involved region areas to the full image area of each sample, \textbf{Region Annotation} specifically refers to the position of each region in image.}
   \label{tab:benchmark_comparison}
 \end{table*}
 
\section{Introduction}
Though MLLMs have attained strong performance on general OCR tasks~\cite{internvl35,mimovl7b,minicpm45v,kimik3}, they still struggle with fine-grained text-rich image understanding, which requires perceiving and understanding texts in small regions of a larger image~\cite{qwen25vl,qwen3vl}. 
Redundant information in the long visual contexts can obscure fine-grained text details, causing MLLMs to overlook or misinterpret key information.

Recent works have sought to evaluate MLLMs on fine-grained TIU tasks~\cite{zhu2026mmdocbench,fu2025ocrbenchv2,liu2024visualwebbench,zhou2025dogr,liu2024fox}. 
Despite their progress, existing fine-grained TIU benchmarks still fall short in:
1) limited image diversity: current benchmarks primarily focus on a few image types, such as documents, whereas text-rich images combine text with various visual elements and exhibit diverse layouts and visual structures across a broader range of image types;
2) incomplete task coverage: existing works tend to emphasize full-image analysis, whereas evaluating fine-grained TIU requires tasks that target local details, such as grounding and recognition within small regions; 
and 3) no granularity differentiation: it is necessary to distinguish different granularity levels to reveal how model performance changes from coarse regions to fine details.

To comprehensively evaluate fine-grained TIU capabilities, we introduce FRBench, a holistic benchmark spanning six text-rich image types and five task domains focused on both global layouts and local details. 
It distinguishes three granularity levels based on the area ratio of the target region to the full image, which are coarse-grained, fine-grained, and super fine—grained. 
FRBench not only includes all these image, task, and granularity types but also covers all 90 combinations of them, enabling joint analysis across multiple dimensions, such as examining how each task difficulty varies with region sizes.
Moreover, as Table~\ref{tab:benchmark_comparison} shows, FRBench involves the lowest region area ratio among all compared benchmarks, allowing evaluation on finer text details.

Inspired by the diversity and flexibility of HTML, we propose a versatile HTML-based pipeline for synthesizing fine-grained text-rich images and annotations.
We first convert images from diverse sources into HTML~\cite{mathew2021docvqa,mathew2022infographicvqa,masry2022chartqa,tanaka2023slidevqa,wang2024webquest,liu2024visualwebbench,kim2024tablevqabench}  and use their original question–answer pairs to locate the evidence DOMs. 
Then we generate structurally similar but distracting new DOMs and insert them alongside the evidence DOM within its original container in the source HTML.
By increasing local information density, we ultimately obtain fine-grained samples.
Since HTML rendering can directly expose the text contents and region coordinates of DOMs, we can obtain accurate annotations for various region-level tasks, such as local text recognition.

Using this pipeline, we automatically generate 2,500 samples, of which 2,190 pass manual check and constitute FRBench.
It yields a pass rate of 87.6\%, demonstrating the robustness of this synthesis pipeline.
We further synthesize 34K samples as training set and propose FineRich, a two-stage training method tailored to fine-grained TIU, which includes:

1) a \rev{prefix-guided} region-to-image OPSD stage that strengthens basic fine-grained text recognition. 
In this stage, the student model recognizes text in target region from the full image, while the teacher model's input is the crop of target region, providing more precise supervision on text details.
\rev{Unlike Vision-OPD~\citep{yuan2026visionopd}, we additionally introduce a prefix guide to mitigate noise from the student model during the region-to-image OPSD.}
It first compares the first \(K\) output tokens (prefix) of the student and teacher. 
A mismatch indicates that the student has perceived incorrect region, where FineRich replaces its prefix with the teacher prefix to guide student to focus on correct regions and gradually optimize its grounding.
When their prefixes match, FineRich will retain the full student rollout to boost its fine-grained recognition;
and 2) a multi-task GRPO stage jointly optimizes multiple fine-grained TIU tasks with various task-specific rewards. 
It develops expertise for each task, advancing the model from recognizing local text to understanding its semantic contents.

We evaluate both open-source and closed-source MLLMs on FRBench across all task, image, granularity types and their combinations, providing a comprehensive assessment of existing MLLMs on fine-grained TIU. 
\rev{Experiments show that FineRich can substantially improve fine-grained TIU and achieves leading performance on our FRBench, where even the trained 4B model can outperform existing hundred-billion-parameter MLLMs.}
It is worth noting that, FineRich also achieves gains on other fine-grained TIU benchmarks and general OCR benchmarks, suggesting its remarkable generalization.
\rev{Comprehensive ablations are conducted to demonstrate the contribution of the synthesized training data and components of the proposed FineRich training recipe, respectively.}

\section{Related Work}

\textbf{General OCR Benchmarks.}
Existing OCR benchmarks cover diverse image types and tasks. 
DocVQA~\cite{mathew2021docvqa} and InfographicVQA~\cite{mathew2022infographicvqa} evaluate document and infographic QA, while ChartQA~\cite{masry2022chartqa}, CharXiv~\cite{wang2024charxiv}, MMTab~\cite{zheng2024mmtab}, and TableVQA-Bench~\cite{kim2024tablevqabench} target charts and tables. 
SlideVQA~\cite{tanaka2023slidevqa}, MMLongBench-Doc~\cite{ma2024mmlongbenchdoc}, WebSRC~\cite{chen2021websrc}, WebQuest~\cite{wang2024webquest}, and SeedBench2Plus~\cite{li2024seed} extend coverage to slides, multi-page documents, webpages, and maps. 
Beyond QA, OCRBench~\cite{liu2024ocrbench} covers recognition and information extraction, while OmniDocBench~\cite{ouyang2025omnidocbench} and PureDocBench~\cite{li2026puredocbench} assess document parsing. 
These benchmarks primarily emphasize overall recognition and understanding, whereas FRBench targets local textual details across image and task types.

\textbf{Fine-grained Text-rich Image Understanding.}
Recent benchmarks increasingly target local details. 
Fox~\cite{liu2024fox} evaluates region-level recognition, DOGR~\cite{zhou2025dogr} examines document grounding and referring, and VisualWebBench~\cite{liu2024visualwebbench} assesses webpage elements. 
MMDocBench~\cite{zhu2026mmdocbench} combines grounding, recognition, and QA with supporting-region annotations, while OCRBench v2~\cite{fu2025ocrbenchv2} includes text localization and handwritten content extraction. 
TIU-Bench~\cite{zhang2025tiubench} broadens coverage through text reading and structured parsing. 
However, image and task coverage remains uneven, with limited granularity differentiation. 
FRBench instead covers all combinations of six image types, five tasks, and three granularity levels.

\textbf{MLLMs for Fine-grained Text-rich Image Understanding.}
Recent MLLMs emphasize text-rich image understanding through broad general OCR evaluations~\cite{internvl35,minicpm45v,mimovl7b,vteam2025glm45v,kimik3,qwen3.6-27b,qwen35,gpt55,gemini36,kimik26}, but dedicated fine-grained TIU evaluation remains limited. 
Some MLLMs include benchmarks such as OCRBench v2~\cite{fu2025ocrbenchv2}, yet their reported results reveal persistent fine-grained challenges despite strong general OCR capabilities~\cite{qwen3vl,qwen25vl,qwen38}. 
We systematically evaluate open-source and closed-source MLLMs of varying sizes across fine-grained dimensions. 
We also introduce FineRich, a tailored two-stage training method that improves fine-grained perception and understanding, outperforming the evaluated MLLM baselines.

\section{FRBench}
\begin{figure}[h!]
   \centering
    \includegraphics[ width=1.0\textwidth]{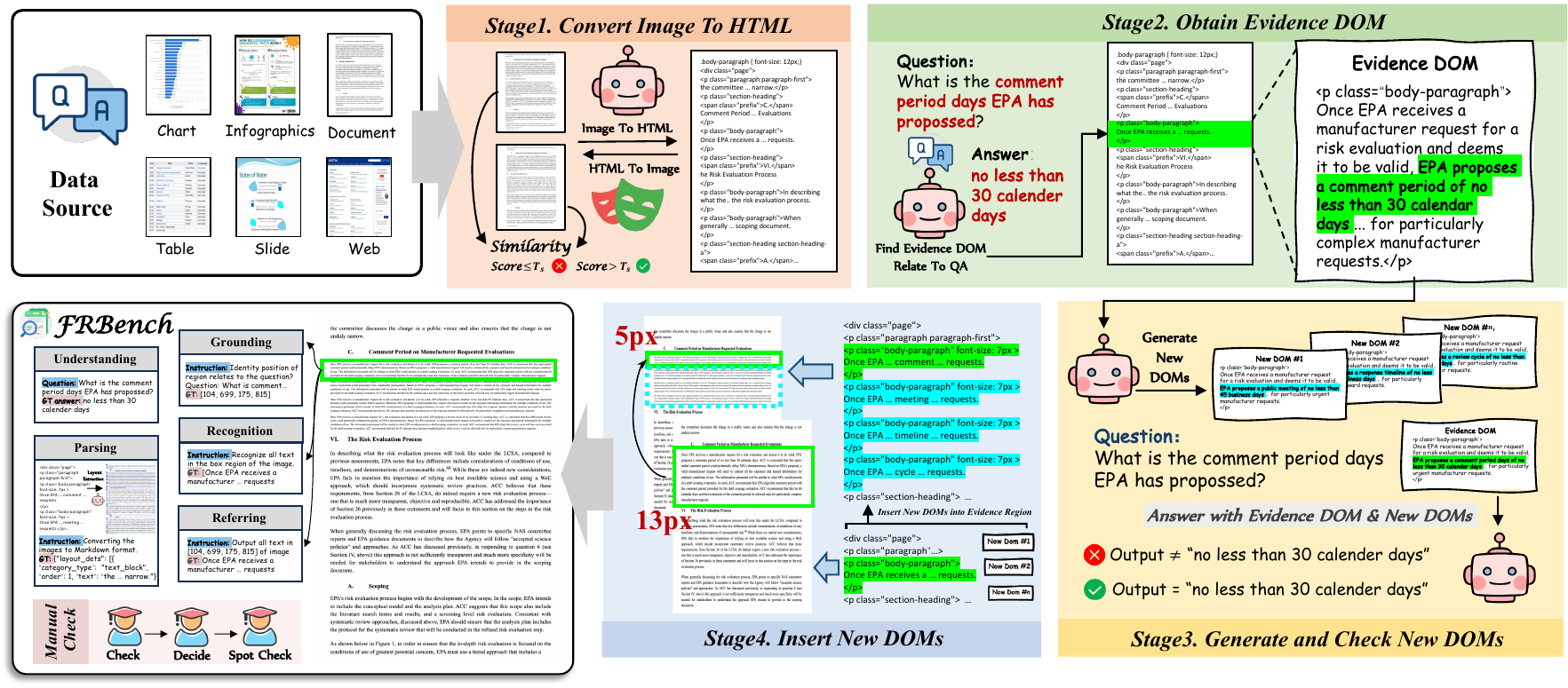}
   \caption{Overview of our HTML-based data synthesis pipeline. 
   We convert source images into HTMLs and then generate and insert new HTML DOMs to increase information density of local regions.
   Via HTML rendering, we can obtain accurate DOM contents and coordinates as annotations for various TIU tasks.
   }
 \label{fig:framework}
 \end{figure}
  
\subsection{Fine-grained Text-rich Image Synthesis}
\label{sec:data_synthesis}
Inspired by diversity and flexibility of HTML, 
which can simulate various types of text-rich images and allow modification of their visual appearance through DOM editing, 
we propose a versatile HTML-based pipeline to synthesize annotations for fine-grained TIU.

\textbf{Convert Image to HTML.}
As shown in Figure~\ref{fig:framework}, we first collect diverse types of text-rich images from existing text recognition and understanding test sets~\cite{mathew2021docvqa,mathew2022infographicvqa,masry2022chartqa,tanaka2023slidevqa,kim2024tablevqabench,liu2024visualwebbench,wang2024webquest}.
We then use an MLLM $M_{I2H}$ to convert these images into HTML.
Since this conversion may introduce information loss or structural distortions, we render the resulting HTML into images using Playwright~\cite{playwright} and compare them with the source images.
The similarity score $s_i$ between source image $p_i^o$ and HTML-rendered image $p_i^h$ of the $i$-th sample is calculated as the average of three metrics: CLIP visual similarity, SSIM structure similarity and BLEU similarity between image texts extracted by EasyOCR~\cite{easyocr}.
Only samples with similarity scores above $T_s$ are retained.

\textbf{Obtain Evidence DOM and Generate New DOMs.}
Then we leverage MLLM $M_L$ to locate the evidence DOM in the generated HTML that support the question–answer pair associated with the source image.
Based on the evidence DOM, we use $M_L$ to generate $n_i$ new DOMs with similar structures but different contents. 
To prevent generating too many new doms to cause excessive information density, 
where final texts cannot be read, we dynamically determine $n_i$ based on the original density of the evidence DOM container $c_i$.
In particular, if $c_i$ contains sibling DOMs, it is considered moderately content-dense, and $n_i$ will be set to $n_s$, where $n_s$ denotes the number of existing DOMs in $c_i$. 
Otherwise, $n_i$ is set to $N_n$ to ensure sufficient DOM expansion.
To prevent generated new doms from invalidating the source question–answer annotation, we additionally ask $M_L$ to answer the source question based on evidence DOM and all generated new DOMs. 
Only when the resulting answer matches the source answer will we retain the new DOMs.

\textbf{Insert New DOMs.}
Finally, we gather all existing DOMs in evidence DOM container together with generated new DOMs and calculate the scaling factor required to fit them within the container. 
We apply CSS styles to keep container size fixed and scale all these DOMs during HTML rendering, thereby increasing local information density.
After converting this edited HTML into image via Playwright, we finally obtain fine-grained text-rich image.

\subsection{Task Construction}

We reuse the source question–answer pair for the synthesized image $p_f$ to construct the understanding task. 
From the rendered HTML, we obtain the evidence DOM text $t_r$ and coordinates $b_r$ for three region-centric tasks (Figure~\ref{fig:framework}). 
Grounding requires predicting $b_r$ given the question. 
Recognition requires reading $t_r$ from region-labeled image $p_f'$, where the bounding box $b_r$ is drawn on $p_f$. 
Referring instead provides $b_r$ as textual coordinates and asks for $t_r$, assessing visual perception and text–visual alignment.
We use $M_L$ to generate OmniDocBench-format annotations~\cite{ouyang2025omnidocbench} from the HTML of $p_f$, requiring structured text recognition outputs. 
For parsing, we further design fine-grained metrics to assess local detail preservation during full-image parsing.

\subsection{Data Statistics}

\textbf{FRBench.}
We synthesize 2,500 samples and perform multi-round manual verification: each sample is checked by at least one annotator, uncertain cases are reviewed by another, and a final random spot check covers 10\% of samples. 
We retain 2,190 samples, yielding an 87.6\% acceptance rate. 
FRBench comprises 876 images across six text-rich image types and five task domains, with distributions detailed in Appendix~\ref{sec:dataset_details}.
Based on the evidence region-to-image area ratio $r$, we define three granularity levels: super fine-grained ($0<r\leq0.2\%$), fine-grained ($0.2\%<r\leq2\%$), and coarse-grained ($2\%<r\leq100\%$). 
FRBench covers all 90 <image, task, granularity> combinations for holistic fine-grained TIU evaluation. 
Its average $r$ is 1.15\%, a 59.79\% reduction from the source HTML-rendered images and lower than those of the compared benchmarks (Table~\ref{tab:benchmark_comparison}), enabling finer-grained evaluation.

\textbf{Training Data.}
Using the same pipeline and images from existing training sets~\cite{mathew2021docvqa,mathew2022infographicvqa,masry2022chartqa}, we synthesize 14K samples across all five task domains for multi-task GRPO and 20K recognition samples for OPSD. 
Only Image-to-HTML conversion requires a powerful MLLM and subsequent steps process limited-length HTML text. 
We therefore replace $M_L$ with a lightweight model $M_L'$ to reduce synthesis costs. 
A manual spot check of 200 training samples yields an 83.5\% acceptance rate, supporting cost-effective data synthesis.

\section{Method}
\label{sec:method}

\begin{figure}[t]
 \centering
 \includegraphics[width=\textwidth]{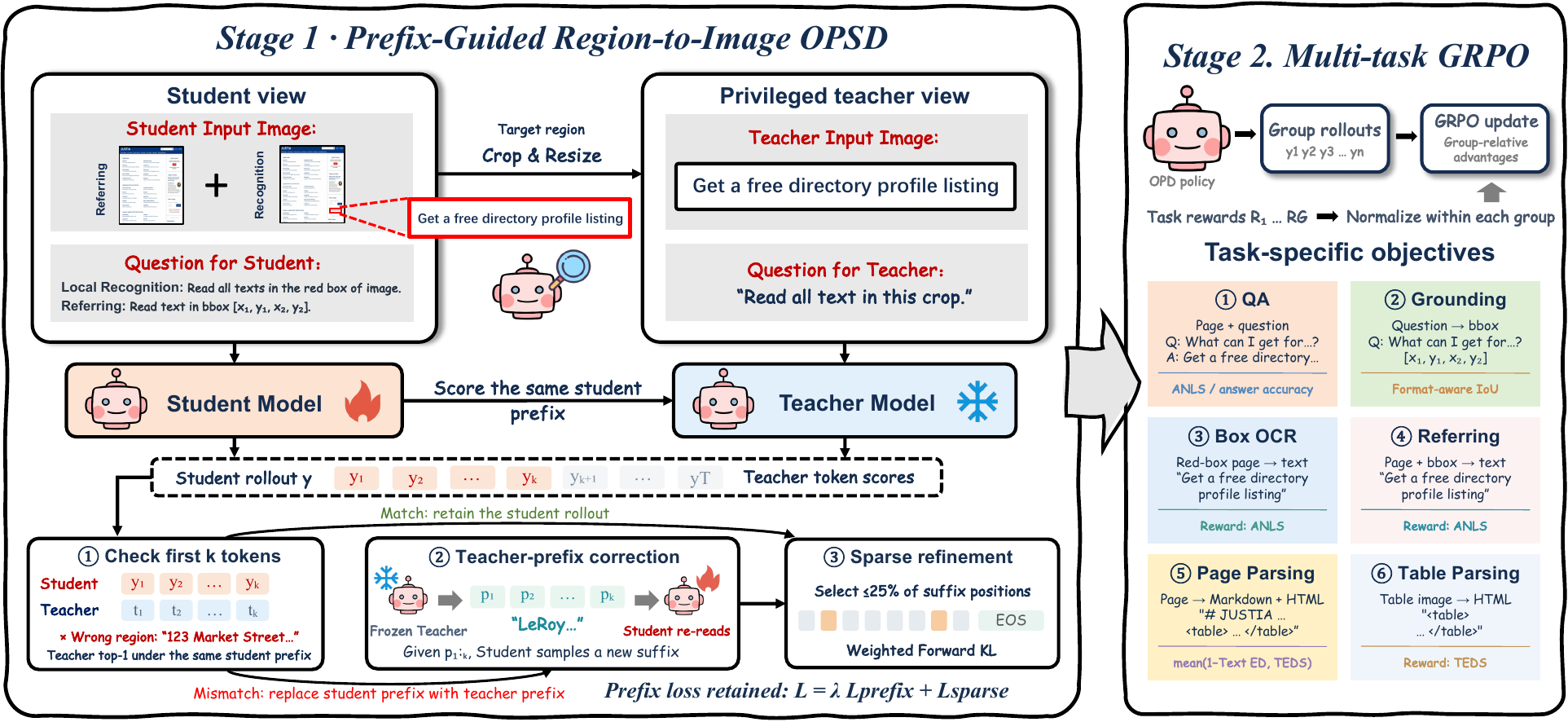}
 \caption{Overview of FineRich. We first transfer crop-level recognition through prefix-guided region-to-image OPSD, then apply multi-task GRPO to refine recognition, referring, grounding, understanding, and parsing.}
 \label{fig:finerich-method}
\end{figure}

\subsection{Prefix-guided Region-to-Image OPSD}
\label{sec:r2i}
\label{sec:prefix-recovery}
\label{sec:sparse-opd}

\textbf{Region-to-Image Transfer.}
Fine-grained text regions are often small and difficult to locate and read amid dense surrounding content.
Given image $x$, instruction $q$, and evidence box $b$, the student reads the full image, while a frozen copy of its initial checkpoint serves as the teacher and reads the target crop.
The crop isolates local text, providing clearer supervision for fine-grained recognition.
Both score a response $z$ under the same preceding text but different visual inputs:
\begin{equation}
 P_{S,t}=\pi_\theta(\cdot\mid x,q,z_{<t}),\qquad
 P_{T,t}=\pi_T(\cdot\mid\operatorname{crop}(x,b),q_b,z_{<t}),
 \label{eq:crop-supervision}
\end{equation}
where $q_b$ requests transcription of the cropped text.
Building on this formulation, FineRich incorporates teacher-guided
prefix detection and correction, sparse token selection with
history-based reliability weighting, and subsequent multi-task
GRPO refinement.

\textbf{Prefix Guidance and Correction.}
An unreliable beginning can lead the student to continue reading the wrong content.
For recognition and referring, we check the first $K$ tokens of a student rollout $y$ against the teacher's top-$k$ candidate sets $\mathcal V_{T,t}^{(k)}$, evaluated under the same student history $y_{<t}$.
If any token falls outside its candidate set, the teacher generates a replacement prefix $p_{1:K}$ from the crop using its own history $p_{<t}$.
The student then regenerates the continuation:
\begin{equation}
 z=\begin{cases}
 p_{1:K}\oplus\hat y_{>K},
 & \text{if } \exists\,t\le K:\ y_t\notin\mathcal V_{T,t}^{(k)},\\
 y, & \text{otherwise},
 \end{cases}
 \qquad
 \hat y_{>K}\sim\pi_\theta(\cdot\mid x,q,p_{1:K}),
 \label{eq:prefix-correction}
\end{equation}
where $\oplus$ denotes concatenation.
The teacher prefix guides the student toward the target text while leaving the continuation student-generated.
The teacher re-scores $z$, and a prefix loss trains the student to reproduce the supplied beginning.

\textbf{Sparse Refinement.}
We focus KL supervision on uncertain or disputed tokens, while reducing supervision after unreliable generated text.
Let $\mathcal C$ contain response positions excluding supplied prefixes.
We rank them by $s_t=[1-(1-h_t)(1-d_t)]w_t$, where $h_t$ is student entropy min--max normalized over $\mathcal C$ with denominator floor $10^{-6}$, and
$d_t=\operatorname{JSD}(\widetilde P_{T,t},\widetilde P_{S,t})/\log 2$.
The distributions $\widetilde P$ use the teacher's top-100 tokens plus residual probability mass.
 
Reliability is
$w_t=\eta_t\exp[\operatorname{clip}(\frac14\sum_{i\in\mathcal C,i<t}v_i,-4,0)]$,
where $v_i=\operatorname{clip}(\log P_{T,i}(z_i)-\log P_{S,i}(z_i),-5,5)$ on teacher-supported tokens and zero otherwise.
We set $\eta_t=0$ if any preceding candidate token falls outside the teacher's top-100 support, and one otherwise.
Selecting the top $\lceil0.25|\mathcal C|\rceil$ positions and removing zero weights gives $\mathcal S$.
We minimize
\begin{equation}
 \mathcal L_{\mathrm{OPSD}}=\mathbb E\!\left[
 \frac{1}{N}\sum_{t\in\mathcal S}
 w_t\operatorname{KL}(\widetilde P_{T,t}\|\widetilde P_{S,t})
 +\lambda\mathcal L_{\mathrm{prefix}}\right],
 \label{eq:sparse-objective}
\end{equation}
where $N=\max(1,|\mathcal C|)$, $\lambda=0.1$, and
$\mathcal L_{\mathrm{prefix}}
=-K^{-1}\sum_{t=1}^{K}\log\pi_\theta(p_t\mid x,q,p_{<t})$
on corrected responses and zero otherwise.
Losses are averaged over responses; teacher targets and selection weights are detached.
At inference, only the student is needed.

\subsection{Multi-Task GRPO Refinement}
\label{sec:multitask-grpo}

Starting from OPSD, we optimize five task domains, with Parsing split into document and table configurations.
Understanding, Recognition, and Referring use ANLS-style similarity; Grounding uses IoU.
Understanding and Grounding scores are multiplied by $0.9+0.1f$, where $f$ indicates valid output format.
Document parsing averages normalized text edit similarity and table TEDS over available element types; table parsing uses TEDS alone.

For each input, the rollout policy samples $G$ responses with rewards $R_i$.
GRPO~\citep{shao2024grpo} uses group-relative advantages and a token-averaged objective:
\begin{equation}
 A_i=\frac{R_i-\bar R}{\sigma_R+10^{-6}},\qquad
 \mathcal L_{\mathrm{GRPO}}
 =-\frac{\sum_{i,t}[
 \ell_{\mathrm{clip}}(r_{i,t},A_i)-\beta\widehat D_{i,t}]}
 {\sum_i|y_i|}.
 \label{eq:grpo-objective}
\end{equation}
Here $\bar R$ and $\sigma_R$ are the group reward mean and sample standard deviation, and $r_{i,t}$ is the current-to-rollout token probability ratio.
The surrogate is $\min\{rA,\operatorname{clip}(r,0.8,1.2)A\}$, floored at $3A$ when $A<0$.
We use $\beta=0.01$ and the sampled reference penalty
$\widehat D=e^\delta-\delta-1$, where $\delta$ is the reference-to-current log-probability ratio. The reference remains frozen at the OPSD checkpoint.

\section{Experiments}
\label{sec:experiment}
\subsection{Benchmarks and Experimental Settings}
\begin{table*}[t]
\centering 
\caption{Comparison results across five fine-grained TIU tasks. Here, the best results are in \textbf{bold} and the second-best results are \underline{underlined}, \textbf{TxE}, \textbf{TDS}, \textbf{CDS}, \textbf{ROE} refer to TextEdit, Table TEDS, Chart TEDS and ReadOrderEdit, respectively. }
\label{tab:task_results}
\begingroup  
\definecolor{FRClosed}{RGB}{243,243,243}
\definecolor{FROpen}{RGB}{243,243,243}
\definecolor{FROurs}{RGB}{243,240,255}
\definecolor{FRSubgroup}{RGB}{235,233,255}
\definecolor{FRHighlight}{RGB}{210,245,218}
\definecolor{FRLightRed}{RGB}{255,235,235}
\definecolor{FRLightCyan}{RGB}{220,255,255}
\definecolor{FRLightBlue}{RGB}{232,242,255}
\definecolor{FRLightOrange}{RGB}{255,240,220}
\definecolor{FRLightGreen}{RGB}{237,242,220}
\setlength{\tabcolsep}{3pt}
\renewcommand{\arraystretch}{1.12}
\newcolumntype{N}{>{\centering\arraybackslash}p{3.7em}}
\newcommand{\FRHeaderSep}{\rule[-1pt]{0.35pt}{10pt}}
\newcommand{\FRHeaderStrut}{\rule[-0.4032\baselineskip]{0pt}{1.344\baselineskip}}
\resizebox{\textwidth}{!}{\begin{tabular}{@{}lc*{15}{N}@{}}
\toprule[1pt] 
\multicolumn{1}{@{}l}{\FRHeaderStrut
  \multirow{2}{*}[-0.112\baselineskip]{\textbf{Models}}}
& \multicolumn{1}{c}{
  \multirow{2}{*}[-0.112\baselineskip]{\textbf{Params}}}
& \multicolumn{2}{c}{\textbf{Understanding}}
& \multicolumn{1}{N}{
  \resizebox{\linewidth}{!}{\textbf{Grounding}}}
& \multicolumn{2}{c}{\textbf{Recognition}}
& \multicolumn{2}{c}{\textbf{Referring}}
& \multicolumn{7}{c}{\textbf{Parsing}}
& \cellcolor{FRHighlight} \\

\cmidrule[\arrayrulewidth](lr){3-4}
\cmidrule[\arrayrulewidth](lr){5-5}
\cmidrule[\arrayrulewidth](lr){6-7}
\cmidrule[\arrayrulewidth](lr){8-9}
\cmidrule[\arrayrulewidth](lr){10-16}

\multicolumn{1}{@{}l}{\FRHeaderStrut}
& {}
& \textbf{ANLS$\uparrow$}
& \textbf{EM$\uparrow$}
& \textbf{IoU$\uparrow$}
& \textbf{ANLS$\uparrow$}
& \textbf{EM$\uparrow$}
& \textbf{ANLS$\uparrow$}
& \textbf{EM$\uparrow$}
& \textbf{TxE$\downarrow$}
& \textbf{TDS$\uparrow$}
& \textbf{CDS$\uparrow$}
& \textbf{ROE$\downarrow$}
& \textbf{RTM$\uparrow$}
& \textbf{RROD$\downarrow$}
& \textbf{AVG$\uparrow$}
& \cellcolor{FRHighlight}
  \multirow{-2}{*}[0.112\baselineskip]{\textbf{Overall$\uparrow$}} \\

\midrule
\multicolumn{17}{c}{\textbf{\textit{Closed-Source Models}}} \\
\midrule
\rowcolor{FRClosed}
GPT5.5 & - & 80.04 & 63.93 & 24.51 & \underline{95.56} & \underline{84.70} & 57.09 & 43.15 & 0.50 & 50.40 & 64.48 & 0.51 & 54.03 & 0.54 & 54.85 & 59.57 \\
\rowcolor{FRClosed}
Gemini3.6 & - & 81.05 & 67.58 & 35.33 & 92.10 & 78.54 & \underline{87.82} & \underline{75.11} & 0.28 & \textbf{82.56} & 61.38 & 0.33 & \underline{70.22} & 0.38 & 71.42 & \underline{72.75} \\
\midrule 
\multicolumn{17}{c}{\textbf{\textit{Open-Source Models}}} \\
\midrule

\rowcolor{FROurs}
\multicolumn{17}{@{}l@{}}{\hspace{3pt}\textbf{\textit{Qwen3-VL Series}}} \\
Qwen3-VL-2B & 2B & 58.25 & 42.24 & 11.78 & 39.32 & 25.11 & 14.67 & 10.50 & 0.30 & 66.87 & 55.08 & 0.36 & 65.03 & 0.42 & 64.29 & 47.65 \\
Qwen3-VL-4B & 4B & 74.73 & 58.45 & 15.95 & 73.85 & 51.83 & 35.44 & 21.00 & 0.22 & 67.77 & 56.63 & \underline{0.31} & 64.67 & 0.40 & 66.83 & 58.41 \\
Qwen3-VL-8B & 8B & 78.55 & 62.10 & 18.00 & 73.96 & 53.42 & 37.74 & 21.69 & 0.25 & 70.69 & 60.68 & 0.34 & 68.25 & 0.41 & 68.55 & 60.31 \\
Qwen3-VL-235B & 235B/22B & 81.76 & \underline{68.49} & 17.81 & 84.98 & 67.12 & 68.39 & 49.09 & 0.25 & 69.09 & 62.84 & 0.33 & 66.70 & 0.40 & 68.37 & 65.80 \\

\rowcolor{FRLightBlue}
\multicolumn{17}{@{}l@{}}{\hspace{3pt}\textbf{\textit{Qwen3.5 Series}}} \\
Qwen3.5-2B & 2B & 65.01 & 49.77 & 6.88 & 25.29 & 9.59 & 9.42 & 3.88 & 0.43 & 49.69 & 51.55 & 0.44 & 50.67 & 0.55 & 52.18 & 39.41 \\
Qwen3.5-4B & 4B & 70.28 & 54.57 & 9.84 & 70.21 & 45.43 & 14.42 & 6.85 & 0.39 & 61.51 & 34.29 & 0.38 & 53.42 & 0.48 & 52.51 & 46.85 \\
Qwen3.5-9B & 9B & 80.19 & 66.89 & 13.47 & 78.65 & 55.48 & 24.95 & 12.79 & 0.36 & 65.78 & 58.33 & 0.40 & 58.82 & 0.49 & 61.78 & 55.55 \\
Qwen3.5-27B & 27B & 81.91 & 65.98 & 19.56 & 88.06 & 69.18 & 51.96 & 30.37 & 0.30 & 67.00 & 56.46 & 0.34 & 62.37 & 0.42 & 63.86 & 62.11 \\
Qwen3.5-122B & 122B/10B & 81.93 & 66.44 & 17.46 & 84.12 & 60.27 & 30.84 & 15.30 & 0.30 & 70.70 & 54.48 & 0.35 & 63.03 & 0.42 & 64.56 & 59.08 \\
Qwen3.5-397B & 397B/17B & \underline{82.19} & 67.58 & 20.79 & 87.63 & 71.92 & 39.08 & 22.15 & 0.35 & 57.02 & 54.27 & 0.38 & 52.72 & 0.53 & 57.20 & 57.31 \\

\rowcolor{FRLightOrange}
\multicolumn{17}{@{}l@{}}{\hspace{3pt}\textbf{\textit{Qwen3.8 Series}}} \\
Qwen3.8-27B & 27B & 81.06 & 64.61 & 25.12 & 84.84 & 61.19 & 55.94 & 32.65 & 0.26 & 73.21 & \textbf{69.49} & 0.32 & 62.78 & 0.38 & 69.77 & 65.76 \\
Qwen3.8-Flash & 125B/6B & 80.95 & 65.07 & 17.66 & 92.23 & 71.00 & 53.24 & 33.33 & 0.33 & 68.12 & 51.88 & 0.37 & 56.24 & 0.48 & 60.78 & 60.90 \\
 
\rowcolor{FRLightGreen}
\multicolumn{17}{@{}l@{}}{\hspace{3pt}\textbf{\textit{Others}}} \\
MiMo-VL-7B-RL & 7B & 17.62 & 13.70 & 5.06 & 65.08 & 38.81 & 7.01 & 3.88 & 0.34 & 39.21 & 0.00 & 0.51 & 54.08 & 0.43 & 39.86 & 31.78 \\
InternVL3.5-8B & 8B & 58.82 & 38.13 & 7.96 & 40.42 & 16.89 & 17.67 & 4.57 & 0.34 & 63.98 & 58.25 & 0.36 & 55.64 & 0.52 & 61.09 & 46.15 \\
MiniCPM-V-4.5 & 9B & 56.85 & 43.15 & 9.81 & 53.12 & 26.94 & 19.98 & 6.16 & 0.27 & 61.95 & 56.40 & 0.34 & 56.52 & 0.48 & 62.04 & 48.49 \\
Qwen3.6-27B & 27B & 81.76 & 67.12 & 16.92 & 90.13 & 67.81 & 52.92 & 35.16 & 0.31 & 69.45 & 53.86 & 0.35 & 57.34 & 0.46 & 62.40 & 61.42 \\
Qwen2.5-VL-72B & 72B & 65.61 & 49.54 & 10.58 & 81.92 & 59.59 & 51.95 & 30.82 & 0.31 & 69.86 & 59.23 & 0.38 & 60.34 & 0.50 & 64.54 & 58.53 \\
GLM-4.6V & 109B & 68.77 & 54.79 & 26.05 & 67.28 & 41.55 & 60.11 & 38.13 & 0.34 & 65.75 & 28.74 & 0.37 & 61.81 & 0.49 & 55.59 & 55.57 \\
GLM-5.3-Flash & 320B/18B & 79.18 & 64.38 & 9.20 & 90.34 & 69.18 & 16.50 & 5.71 & 0.35 & 69.20 & 48.51 & 0.39 & 59.84 & 0.50 & 60.74 & 54.77 \\
Kimi-K2.6 & 1T/32B & 80.71 & 65.75 & 27.61 & 73.41 & 39.95 & 40.66 & 19.41 & 0.30 & 77.78 & 46.87 & 0.35 & 64.22 & 0.45 & 64.80 & 60.20 \\
Kimi-K3 & 2.8T/104B & 77.74 & 63.47 & 13.67 & 89.09 & 68.72 & 20.68 & 10.96 & 0.32 & \underline{80.58} & 57.50 & 0.35 & 63.31 & 0.49 & 67.34 & 58.82 \\
\midrule
\multicolumn{17}{c}{\textbf{\textit{Our Models}}} \\
\midrule
\rowcolor{FRLightRed}
FineRich-4B (Ours) & 4B & 77.43 & 62.79 & \underline{42.22} & 86.26 & 68.26 & 86.87 & 70.09 & \underline{0.18} & 66.72 & 54.50 & \underline{0.31} & 67.57 & 0.40 & 67.59 & 70.39 \\
\rowcolor{FRLightRed}
FineRich-8B (Ours) & 8B & 80.05 & 62.10 & 38.54 & 85.93 & 69.86 & 80.65 & 64.84 & 0.20 & 70.38 & \underline{66.48} & 0.32 & \textbf{71.22} & \underline{0.37} & \underline{72.12} & 71.71 \\
\rowcolor{FRLightRed}
\rev{FineRich-27B (Ours)} & \rev{27B} & \rev{\textbf{88.33}} & \rev{\textbf{79.22}} & \rev{\textbf{60.25}} & \rev{\textbf{96.31}} & \rev{\textbf{85.16}} & \rev{\textbf{88.39}} & \rev{\textbf{75.57}} & \rev{\textbf{0.16}} & \rev{74.58} & \rev{65.26} & \rev{\textbf{0.28}} & \rev{66.98} & \rev{\textbf{0.26}} & \rev{\textbf{72.82}} & \rev{\textbf{78.07}} \\
\bottomrule[1pt]
\end{tabular}} 
\endgroup
\end{table*}

\textbf{Benchmarks.}
For fine-grained TIU, except for our FRBench, we also evaluate FineRich on Fox~\cite{liu2024fox}, DOGR~\cite{zhou2025dogr}, OCRBench v2~\cite{fu2025ocrbenchv2}, MMDocBench~\cite{zhu2026mmdocbench}, and VisualWebBench~\cite{liu2024visualwebbench}.
For general text recognition, we evaluate FineRich on OCRBench~\cite{liu2024ocrbench}, CC-OCR~\cite{yang2025ccocr}, SeedBench2Plus~\cite{li2024seed}, SlideVQA~\cite{tanaka2023slidevqa} and OmniDocBench~\cite{ouyang2025omnidocbench}.

\textbf{Metrics.}
For FRBench, we report \textbf{ANLS$\uparrow$} and \textbf{EM$\uparrow$} for understanding, recognition, and referring, and \textbf{IOU$\uparrow$} for grounding. 
For parsing, we adopt \textbf{TextEdit$\downarrow$}, \textbf{Table TEDS$\uparrow$}, and \textbf{ReadOrderEdit$\downarrow$} from OmniDocBench~\cite{ouyang2025omnidocbench}, and \textbf{Chart TEDS$\uparrow$} from OCRBench v2~\cite{fu2025ocrbenchv2}. 
We further introduce \textbf{Region Text Match (RTM$\uparrow$)} and \textbf{Region Reading Order Distance (RROD$\downarrow$)} to assess local detail preservation during full-image parsing (Appendix~\ref{sec:dataset_details}). 
Parsing \textbf{AVG$\uparrow$} averages four metrics: $1-\mathrm{TextEdit}$, Table TEDS, Chart TEDS, and RTM.
Following the metric-level aggregation protocol of OCRBench v2, \textbf{Overall} averages eight normalized metrics: these four parsing metrics, the three task-specific ANLS scores, and grounding IOU.
Here, since parsing comprises four distinct and important subtasks: text recovery, table parsing, chart parsing, and local evidence preservation, we retain their corresponding metrics when computing Overall. 
 
\textbf{Implementation Details.}
For data synthesis, we leverage Kimi-K2.6~\cite{kimik26} as $M_{I2H}$ to convert images into HTML.
For the following synthesis steps, we leverage Kimi-K2.6~\cite{kimik26} and Qwen3.8-27B as $M_L$ and $M_L^\prime$ for test and training data construction, respectively.
The image similarity score threshold $T_s$ is 0.6 and the RTM threshold $T_{RTM}$ during evaluation is 0.3.
The number of new DOMs to generate $N_n$ is 3.

For training, we initialize FineRich-4B and FineRich-8B from Qwen3-VL-4B and Qwen3-VL-8B, respectively.
\rev{
FineRich-27B is initialized from Qwen3.6-27B. We implement training in veRL. 
For both training stages, we train the 4B and 27B models for one epoch and the 8B model for two epochs, with a learning rate of \(1\times10^{-6}\).
}
For OPSD, we use a frozen teacher, a prefix length of $K=4$, teacher top-100 token distributions, and a sparse token selection ratio of 25\%.
\rev{
The student and teacher are initialized from the same backbone. 
Prefix checking uses the teacher’s top-1 prediction at each of the first four positions, i.e., a candidate-set size of \(k=1\).
}
The prefix loss weight is set to $\lambda=0.1$.
GRPO starts from the OPSD checkpoint, with a clipping range of $[0.8,1.2]$ and a KL coefficient of $\beta=0.01$.
\rev{
Each rollout batch contains 64 prompts with eight responses per prompt, divided into two actor minibatches of 256 responses each.
The maximum prompt and response lengths are 8,192 and 4,096 tokens, respectively.
}

\rev{
For evaluation, we access closed-source models through APIs and deploy open-source models using vLLM on eight NVIDIA A100 GPUs. 
For vLLM inference, we set temperature and top-\(p\) to 1.0 and allow up to 8,192 generated tokens. 
Images are loaded at their stored resolutions, with an average width of 1,871 pixels and an average height of 2,103 pixels.
}

\textbf{Models.}
We conduct evaluation experiments with 21 open-source and 2 closed-source MLLMs on the proposed FRBench.
We select those open-source models with strong text-rich image understanding capabilities, 
including Qwen2.5-VL~\cite{qwen25vl}, Qwen3-VL~\cite{qwen3vl}, Qwen3.5~\cite{qwen35}, Qwen3.6~\cite{qwen3.6-27b} and Qwen3.8~\cite{qwen38} series at different scales, 
MiMo-VL-7B-RL~\cite{mimovl7b}, MiniCPM-V-4.5~\cite{minicpm45v}, InternVL3.5-8B~\cite{internvl35}, GLM-4.6V~\cite{vteam2025glm45v}, Kimi-K2.6~\cite{kimik26} and Kimi-K3~\cite{kimik3}.
For closed-source models, we evaluate recent GPT5.5~\cite{gpt55} and Gemini3.6~\cite{gemini36}.

\subsection{Comparison Results}
\begin{table*}[t]
\centering
\begingroup
\def\FRCombinedTables{1}
\newsavebox{\FRGranTableBox}
\newsavebox{\FRImageTableBox}
\sbox{\FRGranTableBox}{\endlinechar=-1\relax\ifdefined\FRCombinedTables\else
\begin{table*}[t]
\centering
\caption{Comparison results across three granularity levels. The best results are in \textbf{bold} and the second-best results are \underline{underlined}.}
\label{tab:granularity-comparison}
\fi
\begingroup  
\definecolor{FRClosed}{RGB}{243,243,243}
\definecolor{FROpen}{RGB}{243,243,243}
\definecolor{FROurs}{RGB}{243,240,255}
\definecolor{FRSubgroup}{RGB}{235,233,255}
\definecolor{FRHighlight}{RGB}{210,245,218}
\definecolor{FRLightRed}{RGB}{255,235,235}
\definecolor{FRLightCyan}{RGB}{220,255,255}
\definecolor{FRLightBlue}{RGB}{232,242,255}
\definecolor{FRLightOrange}{RGB}{255,240,220}
\definecolor{FRLightGreen}{RGB}{237,242,220}
\setlength{\tabcolsep}{3pt}
\renewcommand{\arraystretch}{1.12}
\ifdefined\FRCombinedTables
\def\FRScoreWidth{5.5em}\else
\def\FRScoreWidth{9.5em}
\fi
\newcolumntype{N}{>{\centering\arraybackslash}p{\FRScoreWidth}}
\newcommand{\FRHeaderSep}{\rule[-6.5pt]{0.35pt}{18pt}}
\newcommand{\FRHeaderCell}[1]{\parbox[c][2\baselineskip][c]{\linewidth}{\centering #1}}
\newcommand{\FRHeaderStrut}{\vphantom{\parbox[c][2\baselineskip][c]{1pt}{}}}
\ifdefined\FRCombinedTables
\let\FRTableScale\relax
\else
\def\FRTableScale{\resizebox{\textwidth}{!}}\fi
\ifdefined\FRCombinedTables
\newcommand{\FRParamCell}[1]{}
\def\FRColumnCount{4}
\def\FRHeaderRange{2-4}
\def\FRBeginTabular{\begin{tabular}{@{}l*{3}{N}@{}}}
\else
\newcommand{\FRParamCell}[1]{& #1}
\def\FRColumnCount{5}
\def\FRHeaderRange{3-5}
\def\FRBeginTabular{\begin{tabular}{@{}lc*{3}{N}@{}}}
\fi
\FRTableScale{\FRBeginTabular
\toprule[1pt]
\multicolumn{1}{@{}l!}{\FRHeaderStrut\textbf{Models}}
\FRParamCell{\multicolumn{1}{c!}{\textbf{Params}}}
& \multicolumn{1}{N!}{\FRHeaderCell{\textbf{Super Fine-}\\\textbf{grained}}}
& \multicolumn{1}{N!}{\FRHeaderCell{\textbf{Fine-}\\\textbf{grained}}}
& \FRHeaderCell{\textbf{Coarse-}\\\textbf{grained}} \\
\midrule
\multicolumn{\FRColumnCount}{c}{\textbf{\textit{Closed-Source Models}}} \\
\midrule
\rowcolor{FRClosed}
GPT5.5 \FRParamCell{-} & 55.51 & 58.18 & 65.46 \\
\rowcolor{FRClosed}
Gemini3.6 \FRParamCell{-} & \underline{69.80} & \underline{73.42} & \underline{73.71} \\
\midrule 
\multicolumn{\FRColumnCount}{c}{\textbf{\textit{Open-Source Models}}} \\
\midrule

\rowcolor{FROurs}
\multicolumn{\FRColumnCount}{@{}l@{}}{\hspace{3pt}\textbf{\textit{Qwen3-VL Series}}} \\
Qwen3-VL-2B \FRParamCell{2B} & 42.01 & 47.52 & 53.74 \\
Qwen3-VL-4B \FRParamCell{4B} & 53.93 & 59.18 & 60.41 \\
Qwen3-VL-8B \FRParamCell{8B} & 57.21 & 61.02 & 60.32 \\
Qwen3-VL-235B \FRParamCell{235B/22B} & 62.62 & 65.92 & 67.79 \\

\rowcolor{FRLightBlue}
\multicolumn{\FRColumnCount}{@{}l@{}}{\hspace{3pt}\textbf{\textit{Qwen3.5 Series}}} \\
Qwen3.5-2B \FRParamCell{2B} & 35.89 & 40.04 & 42.17 \\
Qwen3.5-4B \FRParamCell{4B} & 43.15 & 47.53 & 48.84 \\
Qwen3.5-9B \FRParamCell{9B} & 51.33 & 56.21 & 58.14 \\
Qwen3.5-27B \FRParamCell{27B} & 58.10 & 63.15 & 63.77 \\
Qwen3.5-122B \FRParamCell{122B/10B} & 56.31 & 59.83 & 59.90 \\
Qwen3.5-397B \FRParamCell{397B/17B} & 54.25 & 59.56 & 55.38 \\

\rowcolor{FRLightOrange}
\multicolumn{\FRColumnCount}{@{}l@{}}{\hspace{3pt}\textbf{\textit{Qwen3.8 Series}}} \\
Qwen3.8-27B \FRParamCell{27B} & 65.13 & 66.58 & 61.19 \\
Qwen3.8-Flash \FRParamCell{125B/6B} & 57.26 & 62.33 & 60.82 \\
 
\rowcolor{FRLightGreen}
\multicolumn{\FRColumnCount}{@{}l@{}}{\hspace{3pt}\textbf{\textit{Others}}} \\
MiMo-VL-7B-RL \FRParamCell{7B} & 30.44 & 33.21 & 30.02 \\
InternVL3.5-8B \FRParamCell{8B} & 38.82 & 47.36 & 50.82 \\
MiniCPM-V-4.5 \FRParamCell{9B} & 44.11 & 48.79 & 53.23 \\
Qwen3.6-27B \FRParamCell{27B} & 60.92 & 61.61 & 60.50 \\
Qwen2.5-VL-72B \FRParamCell{72B} & 54.60 & 58.77 & 62.13 \\
GLM-4.6V \FRParamCell{109B} & 49.73 & 56.18 & 59.88 \\
GLM-5.3-Flash \FRParamCell{} & 50.33 & 55.17 & 58.55 \\
Kimi-K2.6 \FRParamCell{1T/32B} & 56.73 & 60.61 & 63.16 \\
Kimi-K3 \FRParamCell{2.8T/104B} & 54.44 & 59.10 & 62.57 \\
\midrule
\multicolumn{\FRColumnCount}{c}{\textbf{\textit{Our Models}}} \\
\midrule
\rowcolor{FRLightRed}
FineRich-4B (Ours) & 62.57 & 71.44 & \textbf{76.01} \\
\rowcolor{FRLightRed}
FineRich-8B (Ours) & 65.78 & 73.23 & 72.87 \\
\rowcolor{FRLightRed}
\rev{FineRich-27B (Ours)} & \rev{\textbf{76.95}} & \rev{\textbf{79.59}} & \rev{72.17} \\
\bottomrule[1pt]
\end{tabular}}
\endgroup
\ifdefined\FRCombinedTables\else\end{table*}\fi
}
\sbox{\FRImageTableBox}{\endlinechar=-1\relax\ifdefined\FRCombinedTables\else
\begin{table*}[t]
\centering
\caption{Comparison results across six image types. Here, we report the overall metric of all tasks for each image type and the best results are in \textbf{bold} and the second-best results are \underline{underlined}.}
\label{tab:image-comparison}
\fi
\begingroup  
\definecolor{FRClosed}{RGB}{243,243,243}
\definecolor{FROpen}{RGB}{243,243,243}
\definecolor{FROurs}{RGB}{243,240,255}
\definecolor{FRSubgroup}{RGB}{235,233,255}
\definecolor{FRHighlight}{RGB}{210,245,218}
\definecolor{FRLightRed}{RGB}{255,235,235}
\definecolor{FRLightCyan}{RGB}{220,255,255}
\definecolor{FRLightBlue}{RGB}{232,242,255}
\definecolor{FRLightOrange}{RGB}{255,240,220}
\definecolor{FRLightGreen}{RGB}{237,242,220}
\setlength{\tabcolsep}{3pt}
\renewcommand{\arraystretch}{1.12}
\ifdefined\FRCombinedTables
\def\FRScoreWidth{5.5em}\else
\def\FRScoreWidth{7em}
\fi
\newcolumntype{N}{>{\centering\arraybackslash}p{\FRScoreWidth}}
\newcommand{\FRHeaderSep}{\rule[-6.5pt]{0.35pt}{18pt}}
\newcommand{\FRHeaderCell}[1]{\parbox[c][2\baselineskip][c]{\linewidth}{\centering #1}}
\newcommand{\FRHeaderStrut}{\vphantom{\parbox[c][2\baselineskip][c]{1pt}{}}}
\ifdefined\FRCombinedTables
\let\FRTableScale\relax
\else
\def\FRTableScale{\resizebox{\textwidth}{!}}\fi
\ifdefined\FRCombinedTables
\newcommand{\FRParamCell}[1]{}
\def\FRColumnCount{7}
\def\FRHeaderRange{2-7}
\def\FRBeginTabular{\begin{tabular}{@{}l*{6}{N}@{}}}
\else
\newcommand{\FRParamCell}[1]{& #1}
\def\FRColumnCount{8}
\def\FRHeaderRange{3-8}
\def\FRBeginTabular{\begin{tabular}{@{}lc*{6}{N}@{}}}
\fi
\FRTableScale{\FRBeginTabular
\toprule[1pt]
\multicolumn{1}{@{}l!}{\FRHeaderStrut\textbf{Models}}
\FRParamCell{\multicolumn{1}{c!{\FRHeaderSep}}{\textbf{Params}}}
& \multicolumn{1}{N!}{\FRHeaderCell{\textbf{Document}}}
& \multicolumn{1}{N!}{\FRHeaderCell{\textbf{Infographics}}}
& \multicolumn{1}{N!}{\FRHeaderCell{\textbf{Chart}}}
& \multicolumn{1}{N!}{\FRHeaderCell{\textbf{Table}}}
& \multicolumn{1}{N!}{\FRHeaderCell{\textbf{Slide}}}
& \FRHeaderCell{\textbf{WebPage}} \\
\midrule
\multicolumn{\FRColumnCount}{c}{\textbf{\textit{Closed-Source Models}}} \\
\midrule
\rowcolor{FRClosed}
GPT5.5 \FRParamCell{-} & 56.41 & 57.52 & 68.78 & 69.77 & 59.65 & 53.43 \\
\rowcolor{FRClosed}
Gemini3.6 \FRParamCell{-} & \underline{76.58} & 72.66 & 67.00 & \textbf{79.92} & 69.82 & 71.86 \\
\midrule 
\multicolumn{\FRColumnCount}{c}{\textbf{\textit{Open-Source Models}}} \\
\midrule

\rowcolor{FROurs}
\multicolumn{\FRColumnCount}{@{}l@{}}{\hspace{3pt}\textbf{\textit{Qwen3-VL Series}}} \\
Qwen3-VL-2B \FRParamCell{2B} & 46.01 & 30.07 & 43.06 & 53.01 & 45.12 & 41.99 \\
Qwen3-VL-4B \FRParamCell{4B} & 62.10 & 55.98 & 50.25 & 59.55 & 60.62 & 58.90 \\
Qwen3-VL-8B \FRParamCell{8B} & 63.77 & 57.59 & 51.54 & 60.82 & 62.99 & 63.68 \\
Qwen3-VL-235B \FRParamCell{235B/22B} & 64.69 & 69.10 & 66.71 & 68.27 & 66.24 & 67.73 \\

\rowcolor{FRLightBlue}
\multicolumn{\FRColumnCount}{@{}l@{}}{\hspace{3pt}\textbf{\textit{Qwen3.5 Series}}} \\
Qwen3.5-2B \FRParamCell{2B} & 41.34 & 32.86 & 37.95 & 42.41 & 38.22 & 33.94 \\
Qwen3.5-4B \FRParamCell{4B} & 53.14 & 37.87 & 35.52 & 52.62 & 40.70 & 45.45 \\
Qwen3.5-9B \FRParamCell{9B} & 58.91 & 47.09 & 50.45 & 56.70 & 59.09 & 54.60 \\
Qwen3.5-27B \FRParamCell{27B} & 66.80 & 63.73 & 56.98 & 63.53 & 61.52 & 66.72 \\
Qwen3.5-122B \FRParamCell{122B/10B} & 62.75 & 59.27 & 54.87 & 61.37 & 60.60 & 56.26 \\
Qwen3.5-397B \FRParamCell{397B/17B} & 64.12 & 60.33 & 57.10 & 58.05 & 52.75 & 61.10 \\

\rowcolor{FRLightOrange}
\multicolumn{\FRColumnCount}{@{}l@{}}{\hspace{3pt}\textbf{\textit{Qwen3.8 Series}}} \\
Qwen3.8-27B \FRParamCell{27B} & 70.44 & 60.82 & 61.85 & 58.64 & 68.54 & 69.19 \\
Qwen3.8-Flash \FRParamCell{125B/6B} & 69.07 & 59.20 & 57.50 & 61.44 & 62.62 & 63.94 \\
 
\rowcolor{FRLightGreen}
\multicolumn{\FRColumnCount}{@{}l@{}}{\hspace{3pt}\textbf{\textit{Others}}} \\
MiMo-VL-7B-RL \FRParamCell{7B} & 38.90 & 37.29 & 27.04 & 28.64 & 43.10 & 41.00 \\
InternVL3.5-8B \FRParamCell{8B} & 44.02 & 33.44 & 42.41 & 51.07 & 49.30 & 32.17 \\
MiniCPM-V-4.5 \FRParamCell{9B} & 47.99 & 37.57 & 42.73 & 53.92 & 41.23 & 40.57 \\
Qwen3.6-27B \FRParamCell{27B} & 69.24 & 61.24 & 56.24 & 62.77 & 65.16 & 61.33 \\
Qwen2.5-VL-72B \FRParamCell{72B} & 60.02 & 54.68 & 54.87 & 63.15 & 58.64 & 52.97 \\
GLM-4.6V \FRParamCell{109B} & 61.74 & 51.99 & 50.65 & 60.89 & 63.82 & 59.49 \\
GLM-5.3-Flash \FRParamCell{} & 57.54 & 47.17 & 53.24 & 58.19 & 50.97 & 49.75 \\
Kimi-K2.6 \FRParamCell{1T/32B} & 66.63 & 56.99 & 54.72 & 65.07 & 61.52 & 58.64 \\
Kimi-K3 \FRParamCell{2.8T/104B} & 59.48 & 52.41 & 57.70 & 66.46 & 50.90 & 47.42 \\
\midrule
\multicolumn{\FRColumnCount}{c}{\textbf{\textit{Our Models}}} \\
\midrule
\rowcolor{FRLightRed}
FineRich-4B (Ours) & 71.66 & 59.43 & 74.84 & \underline{76.05} & 71.49 & 71.44 \\
\rowcolor{FRLightRed}
FineRich-8B (Ours) & 71.04 & \underline{75.24} & \underline{78.84} & 71.22 & \underline{71.69} & \underline{76.93} \\
\rowcolor{FRLightRed}
\rev{FineRich-27B (Ours)} & \rev{\textbf{78.37}} & \rev{\textbf{84.73}} & \rev{\textbf{87.87}} & \rev{65.89} & \rev{\textbf{85.52}} & \rev{\textbf{88.28}} \\
\bottomrule[1pt]
\end{tabular}}
\endgroup
\ifdefined\FRCombinedTables\else\end{table*}\fi
}
\ExplSyntaxOn
\cs_set:Npn \FRScaledPanelWidth #1
  {
    \fp_to_dim:n
      {
        \dim_to_fp:n { \textwidth } * \dim_to_fp:n { #1 }
        / \dim_to_fp:n { \wd\FRGranTableBox + \wd\FRImageTableBox + 12pt }
      }
  }
\ExplSyntaxOff
\begin{minipage}[t]{\FRScaledPanelWidth{\wd\FRGranTableBox}}
  \caption{Comparison results across three granularity levels. Here we report task Overall.}
\label{tab:granularity_result}
\end{minipage}\hfill
\begin{minipage}[t]{\FRScaledPanelWidth{\wd\FRImageTableBox}}
\caption{Comparison results across six image types. Here, we report the overall metric of all tasks for each image type and the best results are \textbf{bold} and second-bests are \underline{underlined}.}
\label{tab:image_result}
\end{minipage}
\par\noindent
\resizebox{\textwidth}{!}{\begin{tabular}{@{}c@{\hspace{12pt}}c@{}}
\usebox{\FRGranTableBox} & \usebox{\FRImageTableBox}
\end{tabular}}
\endgroup
\end{table*}

\begin{wrapfigure}{r}{0.36\textwidth}
   \centering
   \includegraphics[width=\linewidth]{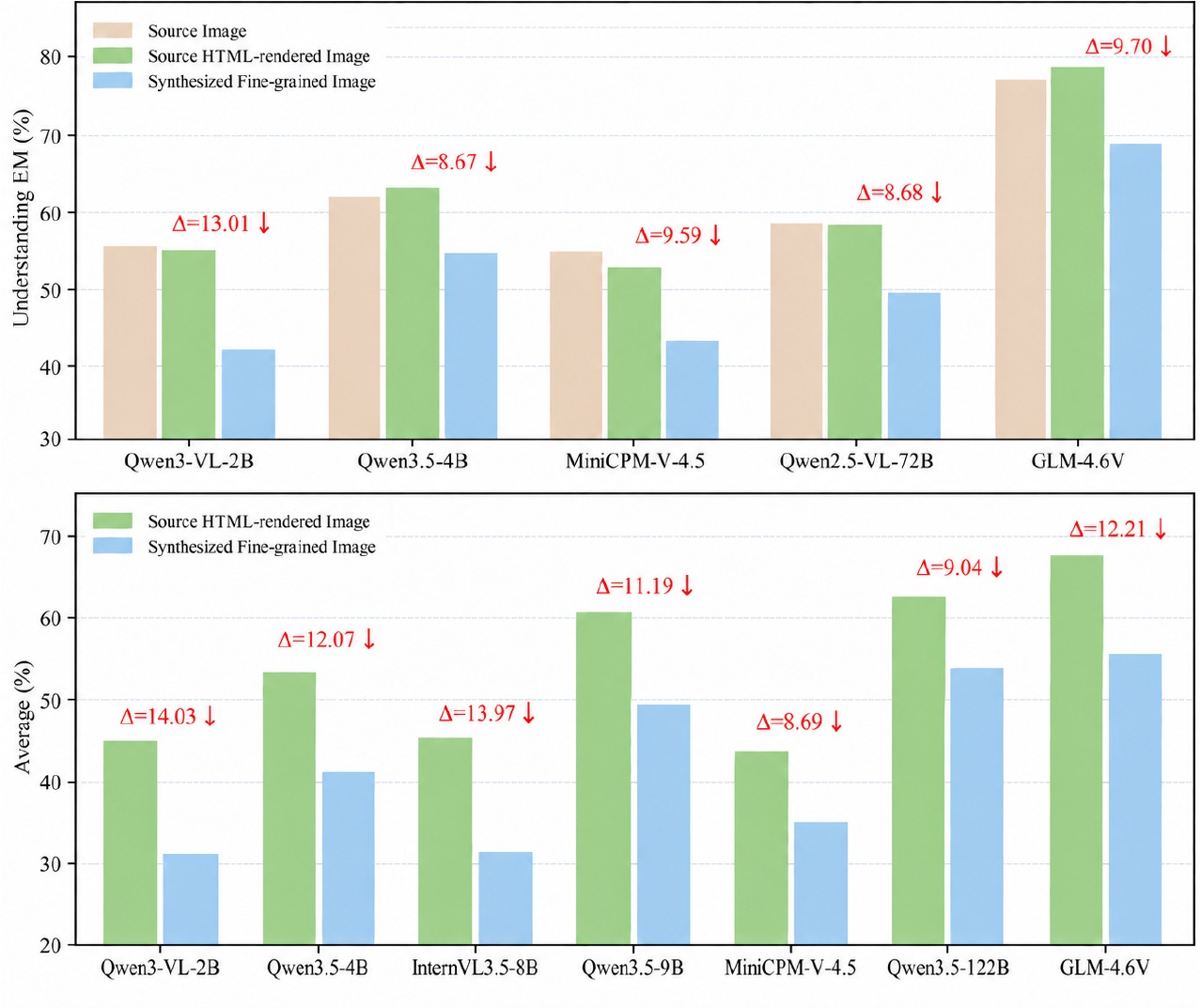}
   \captionsetup{font=scriptsize,skip=3pt}
   \caption{Comparison results with different MLLMs on Source, Source HTML-rendered and Synthesized Fine-grained images using multiple TIU tasks. Here, Average refers to the average score of Understanding ANLS, Grounding IOU, Recognition ANLS and Referring ANLS.}
   \label{fig:ablation_source_synthesis}
   \end{wrapfigure}
\rev{
\textbf{FRBench Leaderboard.}
Table~\ref{tab:task_results},~\ref{tab:granularity_result} and ~\ref{tab:image_result} show performance of diverse MLLMs on FRBench across different tasks, granularities and image types, highlighting the following challenges in fine-grained TIU:
}
\textbf{1) challenge on different tasks:}
Table~\ref{tab:task_results} highlights several challenges in fine-grained TIU. 
Grounding remains challenging, as MLLMs struggle to precisely locate evidence regions. 
Lower performance on referring than recognition suggests limitations in text-visual alignment, particularly in mapping textual coordinates to image regions. 
For parsing, models still struggle to preserve local textual details when processing the full image.
Larger models generally achieve better overall performance, but dense models often outperform sparse models even with fewer parameters;
\textbf{2) challenge on different granularity levels:}
in Table~\ref{tab:granularity_result}, most models perform worse at finer granularities, highlighting the difficulty of perceiving and understanding text within small regions.
However, some results show a decline from fine-grained to coarse-grained regions. 
This is because the effect of granularity varies across tasks, and we provide a further analysis in Appendix~\ref{sec:more_results};
\textbf{3) challenge on different image types:}
as shown in Table~\ref{tab:image_result}, performance varies considerably across image types, with charts generally posing greater challenges than other types. 
We find that Chart understanding often requires jointly interpreting axes, legends, and values, demanding stronger capabilities to perceive and understand these elements together.
Infographics also remain difficult for many MLLMs, while performance on slides and webpages varies across models. 
These differences suggest that fine-grained TIU capabilities do not transfer uniformly across image types.
We also report task-specific performance across different image types in Appendix~\ref{sec:more_results} to further examine their distinct characteristics in fine-grained TIU.
 
\textbf{Generalization of FineRich to Other Benchmarks.}
Tables~\ref{tab:task_results}, \ref{tab:granularity_result} and \ref{tab:image_result} prove that FineRich can significantly improve fine-grained TIU on FRBench\rev{, achieving a leading performance}.
\rev{We want to declare that our training data only leverages training splits of DocVQA, InfoVQA, and ChartQA, while table, slide and webpage data are absent from our training set but account for 48.2\% of FRBench.
On samples of these three image types, FineRich-4B improves over Qwen3-VL-4B by 27.71\%, 17.93\% and 21.29\%, respectively, demonstrating out-of-domain generalization for unseen image types.}

Table~\ref{tab:finegrained-external} shows that FineRich improves fine-grained TIU on external benchmarks, with the average rising 10.5\% at 4B, 7.9\% at 8B and 14.1\% at 27B.
These results support improved transfer of localization and fine-grained understanding capabilities.
Table~\ref{tab:general-external} also shows that the fine-grained gains are accompanied by higher average scores on general OCR at all three model scales.
And the average score even achieves a 6.0\% improvement at 27B.
\rev{Gains on general OCR seems more limited than fine-grained TIU, which we think is because FineRich focus on fine-grained tasks, such as grounding and recognition for local regions while general OCR benchmarks assess a broader range of skills, where fine-grained tasks only occupies a small part.
For example, only 11.33\% of CC-OCR samples are related to fine-grained recognition. On this fine-grained subset, FineRich-4B achieves 10.83\% gain.
But across CC-OCR as a whole, it just gets 2.01\% gain.}

\subsection{Ablation Study}

\begin{table}[t]
\centering
\definecolor{FRHighlight}{RGB}{210,245,218}
\definecolor{FRGainGreen}{HTML}{14532D}
\newcommand{\FRScoreWithGain}[2]{\phantom{\textsuperscript{#2}}#1\textbf{\textsuperscript{\textcolor{FRGainGreen}{#2}}}}
\definecolor{FRLightRed}{RGB}{255,235,235}
\definecolor{FRLightCyan}{RGB}{220,255,255}
\small 
\setlength{\tabcolsep}{3pt}
\captionsetup{skip=3pt}
\caption{Comparison with the baselines on fine-grained TIU and general OCR benchmarks. Here, MDB denotes MMDocBench and OmniDB is OmniDocBench.}
\label{tab:external-comparison}
\label{tab:finegrained-external}
\label{tab:general-external}
\resizebox{\linewidth}{!}{\begin{tabular}{@{}l*{5}{c}*{5}{c}@{}}
\toprule[1pt]
\multicolumn{1}{@{}l}{\multirow{2}{*}{\textbf{Model}}} & \multicolumn{5}{c}{\textbf{Fine-grained TIU}} & \multicolumn{5}{c}{\textbf{General OCR}} \\
\cmidrule[\arrayrulewidth](lr){2-6}\cmidrule[\arrayrulewidth](lr){7-11}
\multicolumn{1}{@{}l}{} & \shortstack{OCRBench v2} & \shortstack{DOGR} & \shortstack{MDB (F1/IoU)} & \shortstack{Fox} & \multicolumn{1}{c}{\cellcolor{FRHighlight}\textbf{Avg}}
& OCRBench & CC-OCR & SlideVQA & \shortstack{OmniDB} & \cellcolor{FRHighlight}\textbf{Avg} \\
\midrule
\multicolumn{1}{@{}l}{Qwen3-VL-4B} & 61.36 & 57.23 & 70.95/17.52 & 41.74 & 51.14 & 86.90 & 75.49 & 62.83 & 86.71 & 77.98 \\
 FineRich-4B (Ours) & 62.54 & 59.96 & 71.75/25.77 & 54.76 & \FRScoreWithGain{56.51}{+10.5\%} & 87.50 & 77.01 & 63.09 & 88.81 & \FRScoreWithGain{79.10}{+1.4\%} \\
\midrule 
Qwen3-VL-8B & 63.45 & 61.50 & 72.86/17.80 & 43.30 & 53.40 & 90.30 & 79.41 & 64.58 & 86.29 & 80.15 \\
FineRich-8B (Ours) & 64.53 & 64.7 & 73.01/24.53 & 52.4 & \FRScoreWithGain{57.60}{+7.9\%} & 90.20 & 80.74 & 66.69 & 87.93 & \FRScoreWithGain{81.39}{+1.5\%} \\
\midrule
\rev{Qwen3.6-27B} & \rev{65.14} & \rev{58.35} & \rev{77.31/19.89} & \rev{52.12} & \rev{56.05} & \rev{85.90} & \rev{82.00} & \rev{69.38} & \rev{90.71} & \rev{82.00} \\
\rev{FineRich-27B (Ours)} & \rev{66.46} & \rev{67.27} & \rev{86.08/27.83} & \rev{65.05} & \rev{\FRScoreWithGain{63.93}{+14.1\%}} & \rev{90.50} & \rev{86.80} & \rev{77.64} & \rev{92.89} & \rev{\FRScoreWithGain{86.96}{+6.0\%}} \\
\bottomrule[1pt]
\end{tabular}} 
\end{table}

\begin{wraptable}{l}{0.48\textwidth}
\centering
\definecolor{FRHighlight}{RGB}{210,245,218}
\definecolor{FRLightRed}{RGB}{255,235,235}
\definecolor{FRLightCyan}{RGB}{220,255,255}
\captionsetup{font=scriptsize,skip=2pt}
\caption{FineRich component ablation on FRBench. R2I: region-to-image; SR: sparse refinement; PC: prefix correction; P-OPSD: prefix-guided OPSD.}
\label{tab:training-ablation}
\small
\setlength{\tabcolsep}{3pt}
\renewcommand{\arraystretch}{1.05}
\resizebox{\linewidth}{!}{\begin{tabular}{@{}lcccccc@{}}
\toprule[1pt]
\multicolumn{1}{@{}l}{\rev{\textbf{Model}}}
& \rev{\textbf{Und}} 
& \rev{\textbf{Ground}} 
& \rev{\textbf{Recog}} 
& \rev{\textbf{Refer}} 
& \multicolumn{1}{c}{\rev{\textbf{Parse}}}
& \cellcolor{FRHighlight}\rev{\textbf{Overall}} \\
\midrule 
Qwen3-VL-8B & 78.55 & 18.00 & 73.96 & 37.74 & 68.55 & 60.31 \\
\midrule   
\multicolumn{7}{c}{\textbf{\textit{First Stage Ablation}}} \\
\midrule 
\rev{+ SFT} & \rev{77.72} & \rev{19.07} & \rev{84.18} & \rev{54.67} & \rev{68.09} & \rev{63.50} \\
+ R2I OPSD (Vision-OPD~\cite{yuan2026visionopd}) & 72.89 & 23.57 & 85.19 & 81.46 & 62.34 & 64.06 \\
\rev{+ R2I OPSD + SR} & \rev{77.27} & \rev{17.41} & \rev{81.44} & \rev{70.70} & \rev{68.29} & \rev{65.00} \\
\rev{+ R2I OPSD + PC} & \rev{76.41} & \rev{20.50} & \rev{80.79} & \rev{76.27} & \rev{67.75} & \rev{65.62} \\
\rowcolor{FRLightRed} + R2I OPSD + SR + PC (P-OPSD) & 77.90 & 26.15 & 83.42 & 78.29 & 68.52 & \textbf{67.48} \\
\midrule  
\multicolumn{7}{c}{\textbf{\textit{Second Stage Ablation}}} \\
\midrule
+ GRPO & 79.69 & 25.37 & 84.15 & 73.59 & 68.52 & 67.11 \\
\rev{+ SFT + GRPO} & \rev{79.78} & \rev{27.19} & \rev{85.32} & \rev{72.27} & \rev{70.23} & \rev{68.19} \\
\rev{+ R2I OPSD + GRPO} & \rev{80.46} & \rev{31.17} & \rev{84.66} & \rev{76.03} & \rev{70.61} & \rev{69.34} \\
\rowcolor{FRLightRed} + P-OPSD + GRPO (FineRich-8B) & 80.05 & 38.54 & 85.93 & 80.65 & 72.12 & \textbf{71.71} \\
\bottomrule[1pt]
\end{tabular}}
\par\vspace{3pt}
\caption{\rev{Image operation ablation on FRBench. Here, Zoom is $2.25\times$ image scaling and Crop denotes ground-truth evidence crop.}}
\label{tab:image_operation}
\small
\renewcommand{\arraystretch}{1.1}
\rev{\resizebox{\linewidth}{!}{\begin{tabular}{@{}lcccrrrr@{}}
\toprule
\multirow{2}{*}{\textbf{Model}} &
\multicolumn{3}{c}{\textbf{Image Operation}} &
\multirow{2}{*}[-3pt]{\shortstack{\textbf{Recognition}\\\textbf{ANLS}}} &
\multirow{2}{*}[-3pt]{\shortstack{\textbf{Referring}\\\textbf{ANLS}}} &
\multirow{2}{*}[-3pt]{\shortstack{\textbf{Avg. Input}\\\textbf{Tokens}}} &
\multirow{2}{*}[-3pt]{\shortstack{\textbf{Avg. Output}\\\textbf{Tokens}}} \\
\cmidrule(lr){2-4}
& \textbf{None} & \textbf{Zoom} & \textbf{Crop}
& & & & \\
\midrule
Qwen3-VL-8B
& \textcolor{blue}{\ding{51}} &        &        & 73.96 & 37.74 & 3,880 & 55.3 \\
Qwen3-VL-8B
&        & \textcolor{blue}{\ding{51}} &        & 77.94 & 51.90 & 7,929 & 77.2 \\
Qwen3-VL-8B
&        &        & \textcolor{blue}{\ding{51}} & 96.37 & 95.71 & 151   & 62.7 \\
\midrule
\rowcolor{FRLightRed} \textcolor{black}{\textbf{FineRich-8B}} & \textcolor{black}{\textcolor{black}{\ding{51}}} & \textcolor{black}{} & \textcolor{black}{} & \textcolor{black}{85.93} & \textcolor{black}{80.65} & \textcolor{black}{3,880} & \textcolor{black}{{61.8}} \\
\bottomrule
\end{tabular}}}

\end{wraptable}

\textbf{Increased Difficulty of Synthesized Fine-Grained Images}
As shown in the upper part of Figure~\ref{fig:ablation_source_synthesis}, we evaluate understanding task on source images, source HTML-rendered images, and synthesized fine-grained images using their shared question–answer pairs. 
MLLMs achieve similar performance on source images and their HTML-rendered counterparts, as the latter are rendered from HTML converted from the source images and contain essentially the same content.
Performance drops substantially on the synthesized fine-grained images, indicating that smaller evidence regions make understanding more challenging. 
Using the shared evidence DOMs in the source and fine-grained synthesized HTML, we further evaluate grounding, recognition, and referring tasks on both sets of rendered images. 
The lower part of Figure~\ref{fig:ablation_source_synthesis} shows a more significant
\par\newpage\WFclear
\noindent performance drop across these tasks, which are proved to be more sensitive to granularity levels.
    
\rev{\textbf{FineRich Component Ablation.}
To distinguish the contribution of the proposed training strategy from that of synthesized training data, we conducted comparisons using the same backbone and training set but different training strategies in Table~\ref{tab:training-ablation}, showing that:
1) standard SFT variously outperforms the base model, proving that our synthesized data can provide gains even with a common training recipe;
2) in the first stage, prefix-guided OPSD achieves higher performance than both standard SFT and Vision-OPD, demonstrating the benefit of the proposed prefix guidance;
and 3) after multi-task GRPO, FineRich achieves the highest overall score among all baselines trained on the same data, demonstrating the effectiveness of our full two-stage training strategy.}

\rev{\textbf{Image Operation Ablation.}
We add comparisons with default-resolution full-image (None), higher-resolution full-image (Zoom) and ground-truth evidence-crop inference (Crop) in Table~\ref{tab:image_operation}.
Zoom baseline yields limited gains while roughly doubling input tokens.
Crop baseline can serve as an oracle reference here.
FineRich can substantially narrow the performance gap between full-image and crop-based inference, which suggests FineRich perceives evidence region more accurately directly from full image.}

\par\WFclear
\begin{wraptable}{l}{0.48\textwidth}
\centering
\definecolor{FRHighlight}{RGB}{210,245,218}
\captionsetup{font=footnotesize,skip=3pt}
\caption{\rev{Ablation of the sparse token selection ratio on FRBench.
Und, Ground, Recog, Refer, and Parse denote Understanding ANLS,
Grounding IoU, Recognition ANLS, Referring ANLS, and Parsing AVG,
respectively.}}
\label{tab:selection_ratio}
\renewcommand{\arraystretch}{1.2}
\rev{\resizebox{\linewidth}{!}{\begin{tabular}{@{}lcccccc@{}}
\toprule[1pt]
\textbf{Selection Ratio}
& \textbf{Und}
& \textbf{Ground}
& \textbf{Recog}
& \textbf{Refer}
& \textbf{Parse}
& \cellcolor{FRHighlight}\textbf{Overall} \\
\midrule
\textbf{25\%}
& \textbf{77.90} & \textbf{26.15} & \textbf{83.42}
& \textbf{78.29} & \textbf{68.52} & \textbf{67.48} \\
50\%  & 77.70 & 22.08 & 83.03 & 76.34 & 67.23 & 66.01 \\
75\%  & 76.97 & 19.17 & 82.62 & 75.98 & 68.22 & 65.95 \\
100\% & 76.41 & 20.50 & 80.79 & 76.27 & 67.75 & 65.62 \\
\bottomrule[1pt]
\end{tabular}}}
\end{wraptable}

\rev{\textbf{Selection Ratio Ablation.} 
In table~\ref{tab:selection_ratio}, we evaluated selection ratios of 25\%, 50\%, 75\%, and 100\% using the 8B model. 
The ratio specifies the fraction of eligible continuation positions selected for distillation, excluding the supplied corrective prefix. 
The 25\% setting achieves the highest scores across all five task domains, outperforming all other selection ratio settings. 
These results support concentrating distillation on positions prioritized by student uncertainty, teacher–student disagreement, and reliability. 
Increasing the selection ratio includes lower-ranked positions and does not improve performance in these experiments. 
We therefore use 25\% as the default.
}

\section{Conclusion}
In this work, we introduce FRBench, a holistic fine-grained TIU benchmark covering six image types, five task domains, three granularity levels, and all 90 <image, task, granularity> combinations. 
To construct comprehensive fine-grained TIU data, we develop a versatile HTML-based synthesis pipeline that generates diverse fine-grained text-rich images and associated TIU tasks. 
Based on the training data synthesized by this pipeline, we further propose FineRich, a two-stage training method tailored to fine-grained TIU and substantially improves performance on FRBench. 
Notably, FineRich also yields improvements on other fine-grained TIU benchmarks and general OCR benchmarks, demonstrating remarkable generalization.

\section{\rev{LLM Usage Statement}}
\rev{During the data synthesis, we leverage MLLM to convert image to HTML and LLM to locate evidence DOM, generate and verify new DOMs.
The pipeline and model assignments are detailed in Section~\ref{sec:data_synthesis} and Section~\ref{sec:experiment}.
We also leverage MLLM as our training base models and evaluate other MLLMs on fine-grained TIU and general OCR benchmarks.
The training recipe and evaluation setting are detailed in Section~\ref{sec:method} and Section~\ref{sec:experiment}.}

\rev{We independently formulate the research questions, design the experiments, analyze the results, draw the conclusions, and write the manuscript.
GPT-6.1-Sol is only used to refine the language, correct grammar, and assist with the development of selected portions of the experimental code.
We review all AI-assisted text and code line by line, make corrections where needed, and verify that the material is free of unsupported claims, inaccurate figures, and fabricated references.
We take full responsibility for the contents of the paper.}
 
\setlength{\textfloatsep}{\FRSavedTextFloatSep}
\setlength{\dbltextfloatsep}{\FRSavedDblTextFloatSep}
\setlength{\intextsep}{\FRSavedInTextSep}
\captionsetup{skip=10pt}
\bibliography{main}
\bibliographystyle{main}

\appendix
\renewcommand{\topfraction}{0.95}
\renewcommand{\bottomfraction}{0.9}
\renewcommand{\textfraction}{0.05}
\renewcommand{\floatpagefraction}{0.65}
\setcounter{topnumber}{5}
\setcounter{bottomnumber}{5}
\setcounter{totalnumber}{8}
\setlength{\textfloatsep}{12pt plus 2pt minus 2pt}
\setlength{\intextsep}{12pt plus 2pt minus 2pt}
\setlength{\floatsep}{10pt plus 2pt minus 2pt}
\captionsetup{skip=6pt}
\makeatletter
\setlength{\@fptop}{0pt}
\setlength{\@fpsep}{10pt plus 2pt minus 2pt}
\setlength{\@fpbot}{0pt plus 1fil}
\makeatother

\section{Appendix}
\label{sec:appendix}
 
\subsection{Dataset Details}
\label{sec:dataset_details}
 
\begin{figure}[t]
  \centering 
   \includegraphics[ width=1.0\textwidth]{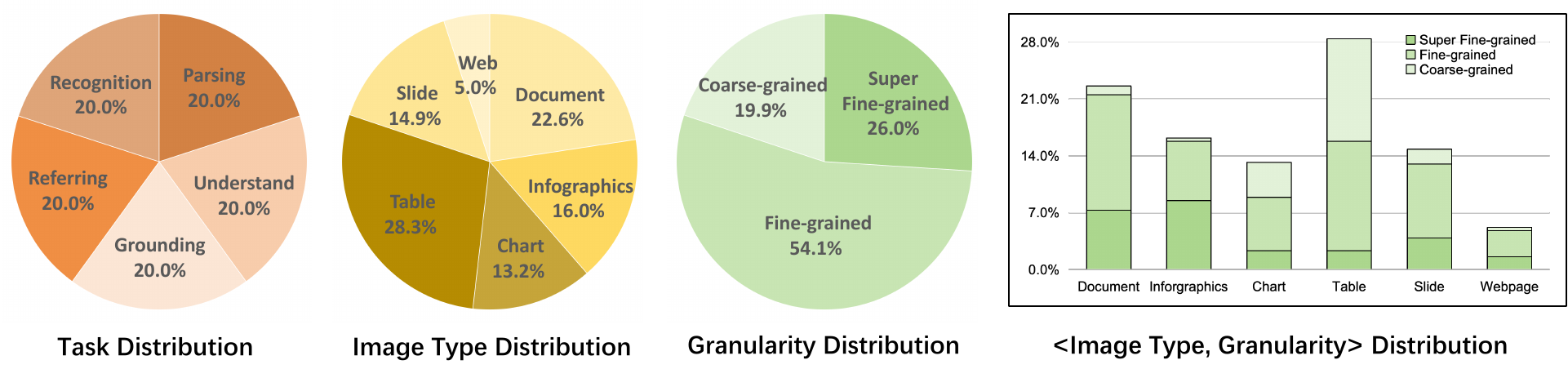}
  \caption{Task type, image type, granularity and <image type, granularity> distribution of FRBench.}
\label{fig:distribution}
\end{figure}

\textbf{Category Distribution of FRBench.}
FRBench contains 2,190 samples, as shown in Figure~\ref{fig:distribution}, evenly distributed across five tasks. 
For image types, it includes 495 document, 350 infographic, 290 chart, 620 table, 325 slide, and 110 webpage samples. 
In terms of granularity level, 570 samples are super fine-grained, 1,185 are fine-grained, and 435 are coarse-grained. 
Fine-grained and super fine-grained instances together constitute 80.1\% of FRBench, emphasizing local text details while retaining coarse-grained samples for comparison.

Figure~\ref{fig:distribution} also shows the combination distribution of <image type, granularity>.
Image type also influences evidence granularity.
Infographics and webpages typically have high information density, of which question-related evidence occupy a small fraction of the image. 
Further scaling these regions makes coarse-grained evidence harder to obtain. 
In contrast, evidence in tables often spans multiple cells, making it more likely to cover a larger area.

\textbf{Evaluation Metrics of RTM and RROD.}
To evaluate how well MLLMs preserve local details when parsing full images, we design two fine-grained parsing metrics, which are Region Text Match score \textbf{(RTM$\uparrow$)} and Region Reading Order Distance \textbf{(RROD$\downarrow$)}:
\par\vspace{3pt}\noindent
\begingroup
\small
\setlength{\abovedisplayskip}{0pt}
\setlength{\belowdisplayskip}{0pt}
\setlength{\abovedisplayshortskip}{0pt}
\setlength{\belowdisplayshortskip}{0pt}
\begin{minipage}[c]{0.43\linewidth}
\begin{equation*}
   \mathrm{RTM}_i =
   \frac{
   \ell\left(\operatorname{LCSubstr}\left(t_{r_i}, t_{\widetilde{B}_i^r}\right)\right)
   }{
   \ell(t_{r_i})
   },
   \end{equation*}
\end{minipage}\hfill
\begin{minipage}[c]{0.55\linewidth}
\begin{equation*}
   \mathrm{RROD}_i =
   \begin{cases}
   \dfrac{\left|I(B_i^r) - I(\widetilde{B_i^r})\right|}{L_{B_i}},
   & \mathrm{RTM}_i > T_{\mathrm{RTM}} \\[2pt]
   1,
   & \mathrm{RTM}_i \leq T_{\mathrm{RTM}}
   \end{cases}
   \end{equation*}
\end{minipage}
\endgroup

\begin{wraptable}{l}{0.48\textwidth}
\vspace{-8pt}
\centering
\captionsetup{font=footnotesize,skip=3pt}
\caption{\rev{Image filtering ratio and complexity distribution of different image types during image-to-html step. All values are percentages (\%).}}
\label{tab:filter_complexity}
\setlength{\tabcolsep}{4pt}
\renewcommand{\arraystretch}{1.2}
\rev{\resizebox{\linewidth}{!}{\begin{tabular}{@{}lccccc@{}}
\toprule[1pt]
\multirow{2}{*}{\textbf{Image Type}}
& \multirow{2}{*}{\textbf{Filtered-out Ratio}}
& \multicolumn{2}{c}{\textbf{Mean Complexity}}
& \multicolumn{2}{c}{\textbf{High-Complexity}} \\
\cmidrule(lr){3-4}\cmidrule(lr){5-6}
& & \textbf{Filtered-out} & \textbf{Retained} & \textbf{Filtered-out} & \textbf{Retained} \\
\midrule
Doc & 27.16 & 80.76 & 68.45 & 18.35 & 29.55 \\
Info & 56.57 & 94.30 & 90.94 & 55.30 & 40.68 \\
Chart & 34.56 & 55.88 & 53.53 & 4.76 & 4.23 \\
Table & 28.68 & 96.36 & 89.23 & 27.66 & 57.48 \\
Slide & 29.03 & 75.14 & 65.69 & 15.64 & 22.38 \\
Web & 60.92 & 56.55 & 59.52 & 10.60 & 9.81 \\
\midrule
\textbf{Total} & \textbf{35.41} & \textbf{70.55} & \textbf{65.97} & \textbf{16.01} & \textbf{21.76} \\
\bottomrule[1pt]
\end{tabular}}}
\end{wraptable}

\noindent
where $t_{r_i}$ is the evidence region text for the $i$-th sample, 
$t_{\widetilde{B_i^r}}$ is the text of the predicted block $\widetilde{B_i^r}$ that matches the ground-truth (GT) block $B_i^r$ containing evidence region. 
This matching is performed during TextEdit evaluation.
$\operatorname{LCSubstr}(\cdot,\cdot)$ returns the longest common substring, and $\ell(\cdot)$ denotes string length.
$I(\cdot)$ denotes the block index in the corresponding GT and predicted text block sequences, and $L_{B_i}$ is the length of GT text block sequence, 
and $T_{\mathrm{RTM}}$ is the threshold for sufficient evidence text recovery. 
If $\mathrm{RTM}_i$ does not exceed $T_{\mathrm{RTM}}$, we consider the full parsing result omits the evidence region and assign the maximum penalty of 1. 

\begin{figure}[!tbp]
   \centering 
    \includegraphics[ width=0.9\textwidth]{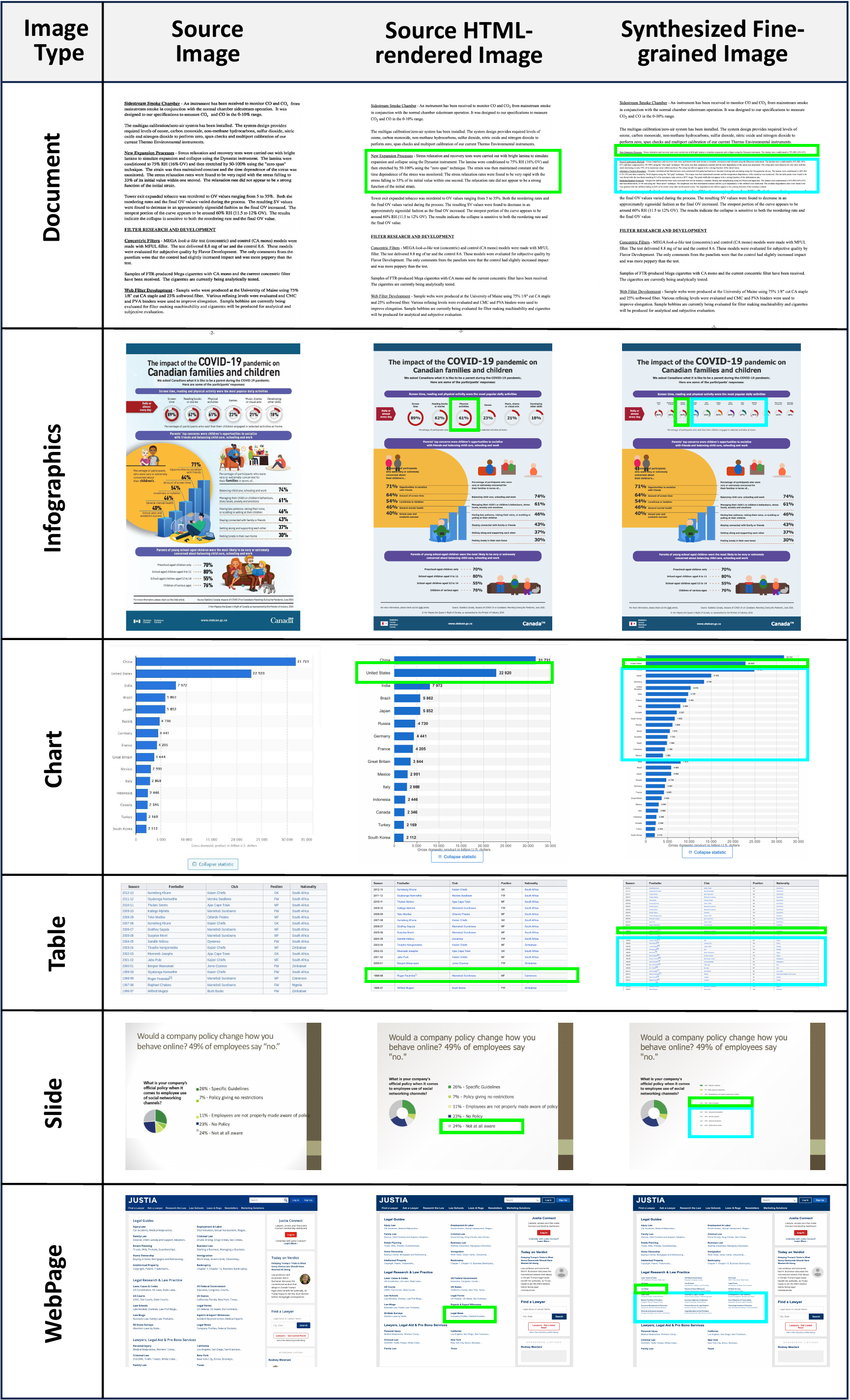}
   \caption{Comparison between source images, source HTML-rendered images and synthesized fine-grained images among six image types. Here, evidence DOM regions are highlighted with green boxes and new generated DOMs are highlighted with blue boxes.}
 \label{fig:source_html_synthesis_comparison}
 \end{figure}

\textbf{Source Image \emph{vs.} Source HTML-rendered Image \emph{vs.} Synthesized Fine-grained Image.}
As shown in Figure~\ref{fig:source_html_synthesis_comparison}, our synthesis pipeline substantially reduces the size of evidence regions while increasing local information density. 
The resulting images remain visually natural, with text of varying sizes across regions, reflecting real-world layouts and their associated fine-grained challenges. 
The retained HTML-rendered images also largely preserve the content and layout of the source images across diverse image types, providing qualitative support for the effectiveness of our similarity-based HTML filtering.

\rev{
\textbf{Image Complexity of FRBench.}
Table~\ref{tab:filter_complexity} shows the distribution of samples filtered out at the image-to-HTML step. 
We use the established multiscale edge-grid coverage (\%) metric to measure image complexity and classify images with scores above 75\% as high-complexity images. 
We have the following observations:
1) the overall image filtered-out rate is 35.41\%. Infographics and web images have higher filter-out rates, primarily because infographics have complex layouts and web images contain real-world photographs. 
Nevertheless, although complex images are relatively difficult to convert, many can still be converted successfully with capable MLLMs such as Kimi-K2.6. 
As shown in Table~\ref{tab:filter_complexity}, the difference in mean complexity between retained and filtered-out images is limited, and the retained set even contains more high-complex images;
2) in the final FRBench, 52.05\% of the source images are high-complex. 
Figure~\ref{fig:ablation_source_synthesis} shows that MLLMs still struggle on the source FRBench images, even for large-scale MLLMs like Qwen2.5-VL-72B. 
These results indicate that our synthesis pipeline can cover difficult ducument.
and 3) we acknowledge that our pipeline can only synthesize born-digital images and its coverage excludes real-world photographs. 
But we have to declare that born-digital images are also common in real-world applications, where FineRich can offer practical benefits. On one hand, we have covered various text-rich image types. 
On the other hand, central contribution of this paper is to propose a reliable data synthesis method for large-scale fine-grained TIU samples. 
Training on such synthesized data can improve fine-grained capabilities and even transfer to real-world images. 
Table~\ref{tab:external-comparison} illustrates gains on DOGR and CC-OCR, which includes realistic photo understanding.
}

\begin{figure}[!tbp]
   \centering 
    \includegraphics[ width=1\textwidth]{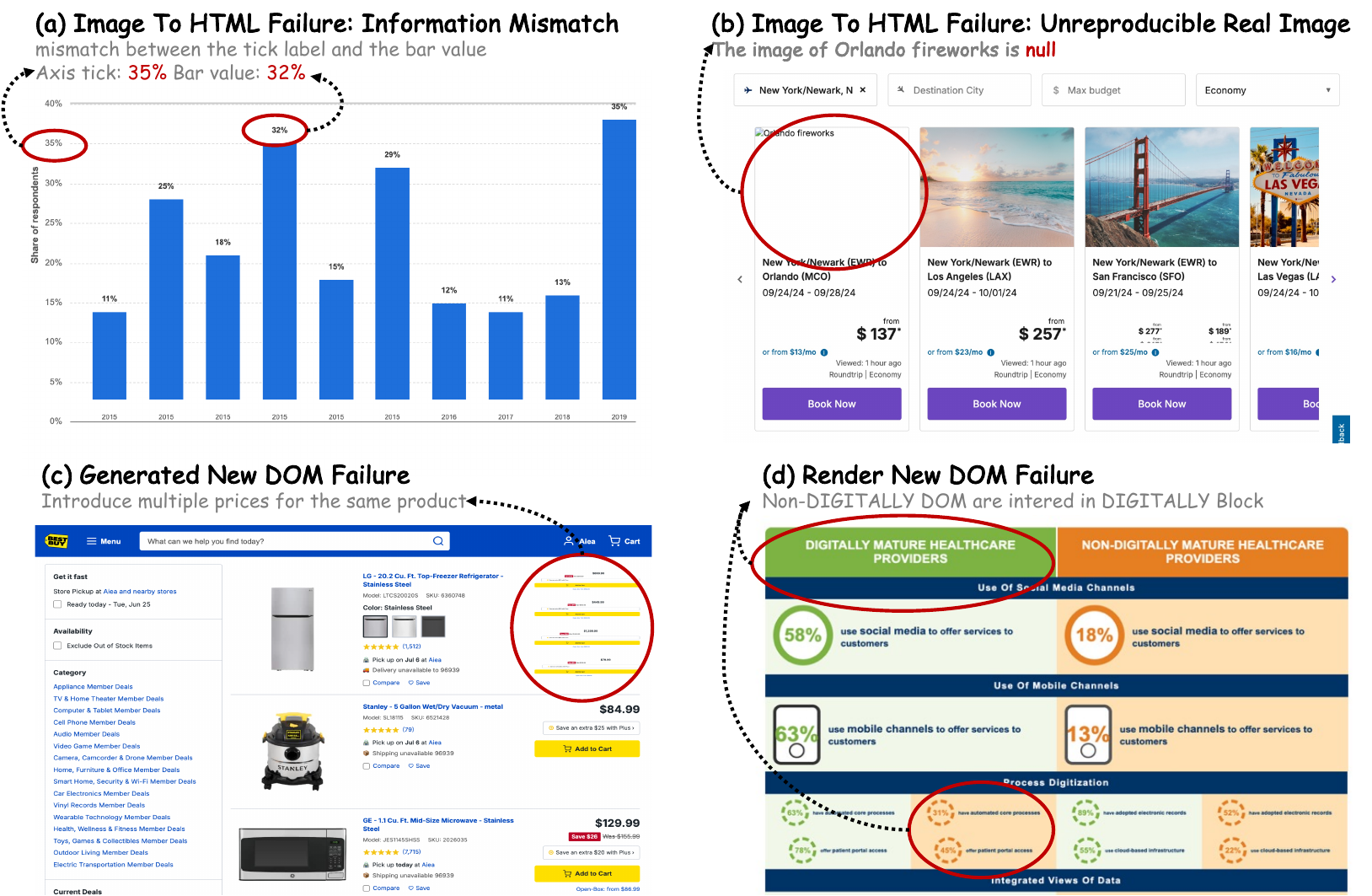}
   \caption{Failure cases in fine-grained data construction. Here, regions leading to construction failure are highlighted in red circles}
 \label{fig:failure_cases}
 \end{figure}

\rev{
\textbf{Failed Synthesized Case Analysis.}
We reviewed all rejected samples and first divide the failures into two categories: cases where the newly inserted DOM elements invalidate the original QA, and cases where the resulting synthetic images are unrealistic. 
The first category accounts for 8.5\% of all failures. For example, in Figure~\ref{fig:failure_cases}(d), orange DOMs representing non-digital providers are placed within the green background for digital providers, breaking the correspondence between visual color and text category.
The second can be further divided into three types: duplicated DOM elements, misaligned visual information (e.g., bars that do not match the chart axes in Figure~\ref{fig:failure_cases}(a)), and missing real photographs (Figure~\ref{fig:failure_cases}(b)). 
These account for 39.4\%, 29.6\%, and 22.5\% of all failures, respectively.
}

\begin{table*}[t]
\centering
\caption{Comparison results of different <granularity, task> combinations. Here, \textbf{Und} refers to ANLS metric of Understanding task, \textbf{Ground} refers to Grounding IOU, \textbf{Recog} refer to Recognition ANLS, \textbf{Refer} refer to Referring ANLS, \textbf{Parse} refer to Parsing AVG metric. Best results are in \textbf{bold} and the second-best results are \underline{underlined}.}
\label{tab:granularity_fine_result}
\begingroup  
\definecolor{FRClosed}{RGB}{243,243,243}
\definecolor{FROpen}{RGB}{243,243,243}
\definecolor{FROurs}{RGB}{243,240,255}
\definecolor{FRSubgroup}{RGB}{235,233,255}
\definecolor{FRHighlight}{RGB}{210,245,218}
\definecolor{FRLightRed}{RGB}{255,235,235}
\definecolor{FRLightCyan}{RGB}{220,255,255}
\definecolor{FRLightBlue}{RGB}{232,242,255}
\definecolor{FRLightOrange}{RGB}{255,240,220}
\definecolor{FRLightGreen}{RGB}{237,242,220}
\setlength{\tabcolsep}{3pt}
\renewcommand{\arraystretch}{1.12}
\newcolumntype{N}{>{\centering\arraybackslash}p{3.7em}}
\newcommand{\FRHeaderStrut}{\rule[-0.4032\baselineskip]{0pt}{1.344\baselineskip}}
\resizebox{\textwidth}{!}{\begin{tabular}{@{}l*{18}{N}@{}}
\toprule[1pt]
\multicolumn{1}{@{}l}{\FRHeaderStrut\multirow{2}{*}[-0.112\baselineskip]{\textbf{Models}}}
& \multicolumn{6}{c}{\textbf{Super Fine-grained}}
& \multicolumn{6}{c}{\textbf{Fine-grained}}
& \multicolumn{6}{c}{\textbf{Coarse-grained}} \\
\cmidrule[\arrayrulewidth](lr){2-7}
\cmidrule[\arrayrulewidth](lr){8-13}
\cmidrule[\arrayrulewidth](lr){14-19}
\multicolumn{1}{@{}l}{\FRHeaderStrut}
& \shortstack{\textbf{Und}}
& \shortstack{\textbf{Ground}}
& \shortstack{\textbf{Recog}}
& \shortstack{\textbf{Refer}}
& \shortstack{\textbf{Parse}}
& \multicolumn{1}{N}{\textbf{Overall}}
& \shortstack{\textbf{Und}}
& \shortstack{\textbf{Ground}}
& \shortstack{\textbf{Recog}}
& \shortstack{\textbf{Refer}}
& \shortstack{\textbf{Parse}}
& \multicolumn{1}{N}{\textbf{Overall}}
& \shortstack{\textbf{Und}}
& \shortstack{\textbf{Ground}}
& \shortstack{\textbf{Recog}}
& \shortstack{\textbf{Refer}}
& \shortstack{\textbf{Parse}}
& \textbf{Overall} \\
\midrule
\multicolumn{19}{c}{\textbf{\textit{Closed-Source Models}}} \\
\midrule
\rowcolor{FRClosed}
GPT5.5 & \textbf{89.65} & 13.26 & \underline{97.81} & 38.24 & 51.28 & 55.51 & 76.39 & 27.27 & \underline{96.38} & 57.73 & 51.91 & 58.18 & 77.37 & 31.70 & 90.37 & 80.07 & 61.04 & 65.46 \\
\rowcolor{FRClosed}
Gemini3.6 & 87.42 & \underline{42.29} & 90.78 & 81.08 & 64.21 & \underline{69.80} & 78.96 & 38.22 & 92.33 & 89.49 & \textbf{72.09} & \underline{73.42} & 78.42 & 18.33 & \textbf{93.20} & \textbf{92.13} & 76.90 & \underline{73.71} \\
\midrule 
\multicolumn{19}{c}{\textbf{\textit{Open-Source Models}}} \\
\midrule

\rowcolor{FROurs}
\multicolumn{19}{@{}l@{}}{\hspace{3pt}\textbf{\textit{Qwen3-VL Series}}} \\
Qwen3-VL-2B & 57.75 & 7.58 & 34.40 & 20.07 & 54.07 & 42.01 & 56.57 & 12.68 & 39.46 & 15.70 & 63.95 & 47.52 & 63.45 & 14.82 & 45.40 & 4.78 & 75.36 & 53.74 \\
Qwen3-VL-4B & 72.16 & 10.73 & 76.14 & 32.82 & 59.90 & 53.93 & 74.09 & 17.33 & 79.01 & 42.79 & 65.06 & 59.18 & 79.82 & 19.04 & 56.77 & 18.83 & 77.20 & 60.41 \\
Qwen3-VL-8B & 80.32 & 15.24 & 73.61 & 39.81 & 62.17 & 57.21 & 77.70 & 20.04 & 79.66 & 43.28 & 66.86 & 61.02 & 78.54 & 16.05 & 58.87 & 19.95 & \underline{77.29} & 60.32 \\
Qwen3-VL-235B & 84.13 & 21.33 & 87.27 & 64.56 & 60.91 & 62.62 & 81.12 & 18.00 & 86.93 & 71.28 & 67.50 & 65.92 & 80.39 & 12.67 & 76.66 & 65.56 & 76.76 & 67.79 \\

\rowcolor{FRLightBlue}
\multicolumn{19}{@{}l@{}}{\hspace{3pt}\textbf{\textit{Qwen3.5 Series}}} \\
Qwen3.5-2B & 65.07 & 7.51 & 15.60 & 12.54 & 46.60 & 35.89 & 61.47 & 8.24 & 29.37 & 10.58 & 52.66 & 40.04 & 74.56 & 2.32 & 26.86 & 2.17 & 57.87 & 42.17 \\
Qwen3.5-4B & 72.03 & 9.81 & 70.95 & 19.30 & 43.28 & 43.15 & 67.49 & 11.09 & 71.83 & 15.12 & 53.68 & 47.53 & 75.57 & 6.47 & 64.86 & 6.11 & 59.42 & 48.84 \\
Qwen3.5-9B & 82.41 & 13.44 & 78.31 & 26.73 & 52.44 & 51.33 & 79.29 & 14.77 & 81.04 & 27.76 & 61.70 & 56.21 & 79.75 & 9.97 & 72.59 & 14.97 & 71.96 & 58.14 \\
Qwen3.5-27B & 88.02 & 15.11 & 90.10 & 50.76 & 55.21 & 58.10 & 80.11 & 23.36 & 88.29 & 55.65 & 64.46 & 63.15 & 78.80 & 15.04 & 84.74 & 43.48 & 72.02 & 63.77 \\
Qwen3.5-122B & 83.69 & 15.56 & 84.01 & 31.62 & 58.90 & 56.31 & 81.97 & 19.18 & 87.45 & 34.80 & 63.81 & 59.83 & 79.54 & 15.27 & 75.17 & 19.03 & 72.55 & 59.90 \\
Qwen3.5-397B & 85.35 & 16.87 & 90.04 & 37.98 & 50.95 & 54.25 & \underline{82.09} & 23.70 & 87.38 & 45.01 & 59.57 & 59.56 & 78.31 & 18.00 & 85.17 & 24.38 & 59.30 & 55.38 \\

\rowcolor{FRLightOrange}
\multicolumn{19}{@{}l@{}}{\hspace{3pt}\textbf{\textit{Qwen3.8 Series}}} \\
Qwen3.8-27B & 85.50 & 28.98 & 87.59 & 64.18 & 63.70 & 65.13 & 80.55 & 26.48 & 85.74 & 60.11 & 69.93 & 66.58 & 76.64 & 16.33 & 78.77 & 33.80 & 70.99 & 61.19 \\
Qwen3.8-Flash & 84.31 & 17.71 & 90.20 & 53.28 & 53.15 & 57.26 & 80.21 & 19.22 & 94.37 & 54.98 & 62.47 & 62.33 & 78.55 & 13.32 & 89.06 & 48.45 & 64.29 & 60.82 \\
 
\rowcolor{FRLightGreen}
\multicolumn{19}{@{}l@{}}{\hspace{3pt}\textbf{\textit{Others}}} \\
MiMo-VL-7B-RL & 16.49 & 3.29 & 73.08 & 10.49 & 35.04 & 30.44 & 20.23 & 5.87 & 69.46 & 6.21 & 40.98 & 33.21 & 11.96 & 5.19 & 42.66 & 4.63 & 43.92 & 30.02 \\
InternVL3.5-8B & 51.06 & 6.57 & 36.50 & 17.91 & 49.63 & 38.82 & 59.71 & 9.29 & 45.30 & 16.94 & 61.90 & 47.36 & 66.56 & 6.14 & 32.26 & 19.32 & 70.56 & 50.82 \\
MiniCPM-V-4.5 & 55.09 & 7.16 & 51.92 & 21.68 & 54.26 & 44.11 & 56.86 & 10.31 & 55.46 & 20.69 & 61.74 & 48.79 & 59.13 & 11.93 & 48.31 & 15.79 & 72.67 & 53.23 \\
Qwen3.6-27B & 85.34 & 17.49 & 93.34 & 57.30 & 58.46 & 60.92 & 81.32 & 18.39 & 90.13 & 52.54 & 62.63 & 61.61 & 78.30 & 12.17 & 85.90 & 48.21 & 64.86 & 60.50 \\
Qwen2.5-VL-72B & 66.63 & 9.70 & 78.05 & 56.52 & 56.47 & 54.60 & 63.02 & 11.74 & 85.92 & 54.13 & 63.84 & 58.77 & 71.32 & 8.57 & 76.07 & 40.01 & 75.27 & 62.13 \\
GLM-4.6V & 66.96 & 25.10 & 68.70 & 57.39 & 44.93 & 49.73 & 66.39 & 28.78 & 68.90 & 66.09 & 54.81 & 56.18 & 77.60 & 19.85 & 61.00 & 47.38 & 68.30 & 59.88 \\
GLM-5.3-Flash & 82.38 & 3.06 & 90.73 & 18.45 & 52.01 & 50.33 & 77.04 & 10.88 & 91.02 & 14.67 & 61.94 & 55.17 & 80.84 & 12.71 & 87.98 & 18.95 & 66.98 & 58.55 \\
Kimi-K2.6 & 80.11 & 24.94 & 65.93 & 46.77 & 59.03 & 56.73 & 80.64 & 30.25 & 76.16 & 42.69 & 63.77 & 60.61 & \underline{81.66} & 23.93 & 75.72 & 27.12 & 74.21 & 63.16 \\
Kimi-K3 & 85.73 & 6.84 & 86.93 & 17.28 & 59.68 & 54.44 & 73.33 & 15.26 & 90.83 & 21.01 & 68.09 & 59.10 & 79.28 & 18.28 & 87.18 & 24.25 & 72.89 & 62.57 \\
\midrule
\multicolumn{19}{c}{\textbf{\textit{Our Models}}} \\
\midrule
\rowcolor{FRLightRed}
FineRich-4B (Ours) & 73.03 & 21.89 & 79.89 & \underline{82.42} & 60.83 & 62.57 & 78.56 & \underline{46.79} & 90.43 & \underline{91.45} & 66.07 & 71.44 & 80.13 & \textbf{56.42} & 83.25 & \underline{80.26} & 77.00 & \textbf{76.01} \\
\rowcolor{FRLightRed}
FineRich-8B (Ours) & 78.87 & 27.22 & 81.83 & 77.57 & \underline{65.18} & 65.78 & 81.16 & 44.97 & 89.74 & 85.51 & 71.12 & 73.23 & 78.57 & 35.87 & 80.92 & 71.47 & \textbf{79.03} & 72.87 \\
\rowcolor{FRLightRed}
\rev{FineRich-27B (Ours)} & \rev{\underline{89.51}} & \rev{\textbf{53.05}} & \rev{\textbf{98.99}} & \rev{\textbf{91.50}} & \rev{\textbf{70.63}} & \rev{\textbf{76.95}} & \rev{\textbf{89.47}} & \rev{\textbf{69.53}} & \rev{\textbf{96.52}} & \rev{\textbf{94.47}} & \rev{\underline{71.68}} & \rev{\textbf{79.59}} & \rev{\textbf{83.64}} & \rev{\underline{44.42}} & \rev{\underline{92.23}} & \rev{67.75} & \rev{72.34} & \rev{72.17} \\
\bottomrule[1pt]
\end{tabular}}
\endgroup

\end{table*}

\subsection{More Results}
\label{sec:more_results}

\begin{wraptable}{l}{0.60\textwidth}
\centering
\captionsetup{font=footnotesize,skip=3pt}
\caption{\rev{Grounding IoU distributions across granularity levels. The $\mathrm{IoU}>0.3$, $>0.5$, and $>0.75$ columns report Acc@0.3, Acc@0.5, and Acc@0.75, respectively. All values are percentages (\%).}}
\label{tab:grounding_iou_distribution}
\setlength{\tabcolsep}{3pt}
\renewcommand{\arraystretch}{1.2}
\rev{\resizebox{\linewidth}{!}{\begin{tabular}{@{}llcccccc@{}}
\toprule[1pt] 
\textbf{Model} & \textbf{Granularity} & $\boldsymbol{\mathrm{IoU}=0}$ & $\boldsymbol{0<\mathrm{IoU}\leq0.3}$ & $\boldsymbol{\mathrm{IoU}>0.3}$ & $\boldsymbol{\mathrm{IoU}>0.5}$ & $\boldsymbol{\mathrm{IoU}>0.75}$ & \textbf{Mean IoU} \\
\midrule
\multirow{3}{*}{GPT5.5} & Super-fine & 51.75 & 30.70 & 17.54 & 8.77 & 1.75 & 13.26 \\
& Fine & 30.38 & 27.85 & 41.77 & 24.05 & 7.17 & 27.27 \\
& Coarse & 3.45 & 50.57 & 45.98 & 34.48 & 12.64 & 31.70 \\
\midrule
\multirow{3}{*}{Kimi-K3} & Super-fine & 76.32 & 13.16 & 10.53 & 5.26 & 2.63 & 6.84 \\
& Fine & 58.65 & 18.99 & 22.36 & 13.92 & 3.80 & 15.26 \\
& Coarse & 44.83 & 33.33 & 21.84 & 14.94 & 8.05 & 18.28 \\
\bottomrule[1pt]
\end{tabular}}}
\end{wraptable}

\textbf{Influence of different granularity levels on different tasks.}
As shown in Table~\ref{tab:granularity_fine_result}, granularity affects task difficulty differently across tasks and models. 
For the four local region-centric tasks, which are understanding, grounding and recognition and referring, models exhibit two distinct trends, reflecting their different sensitivities to two competing challenges: the limited visual information available in small regions and the increased content complexity introduced by large regions. 

Some models continuously degrade from super-fine to fine and coarse regions, indicating that the longer text, richer structure, less precise boundaries, and increased distracting content introduced by larger evidence regions progressively increase the difficulty of identifying and understanding the target information. 

\begin{table*}[t]
\centering
\caption{Comparison results of different <image, task> combinations. Here, \textbf{Und} refers to ANLS metric of Understanding task, \textbf{Ground} refers to Grounding IOU, \textbf{Recog} refer to Recognition ANLS, \textbf{Refer} refer to Referring ANLS, \textbf{Parse} refer to Parsing AVG metric. Best results are in \textbf{bold} and the second-best results are \underline{underlined}.}
\label{tab:image_fine_result}
\label{tab:image_fine_result_doc}
\label{tab:image_fine_result_tab}
\begingroup
\def\FRSharedImageCaption{1}
\ifdefined\FRSharedImageCaption\else
\begin{table*}[t]
\centering
\caption{Comparison results of different <image, task> combinations. Und, Ground, Recog, Refer, and Parse denote Understanding ANLS, Grounding IoU, Recognition ANLS, Referring ANLS, and Parsing AVG, respectively. -- denotes an unreported result.}
\label{tab:image_fine_result_doc}
\fi
\begingroup  
\definecolor{FRClosed}{RGB}{243,243,243}
\definecolor{FROpen}{RGB}{243,243,243}
\definecolor{FROurs}{RGB}{243,240,255}
\definecolor{FRSubgroup}{RGB}{235,233,255}
\definecolor{FRHighlight}{RGB}{210,245,218}
\definecolor{FRLightRed}{RGB}{255,235,235}
\definecolor{FRLightCyan}{RGB}{220,255,255}
\definecolor{FRLightBlue}{RGB}{232,242,255}
\definecolor{FRLightOrange}{RGB}{255,240,220}
\definecolor{FRLightGreen}{RGB}{237,242,220}
\setlength{\tabcolsep}{3pt}
\renewcommand{\arraystretch}{1.12}
\newcolumntype{N}{>{\centering\arraybackslash}p{3.7em}}
\newcommand{\FRHeaderStrut}{\rule[-0.4032\baselineskip]{0pt}{1.344\baselineskip}}
\resizebox{\textwidth}{!}{\begin{tabular}{@{}l*{15}{N}@{}}
\toprule[1pt]
\multicolumn{1}{@{}l}{\FRHeaderStrut\multirow{2}{*}[-0.112\baselineskip]{\textbf{Models}}}
& \multicolumn{5}{c}{\textbf{Document}}
& \multicolumn{5}{c}{\textbf{Infographics}}
& \multicolumn{5}{c}{\textbf{Chart}} \\
\cmidrule[\arrayrulewidth](lr){2-6}
\cmidrule[\arrayrulewidth](lr){7-11}
\cmidrule[\arrayrulewidth](lr){12-16}
\multicolumn{1}{@{}l}{\FRHeaderStrut}
& \textbf{Und}
& \textbf{Ground}
& \textbf{Recog}
& \textbf{Refer}
& \multicolumn{1}{N}{\textbf{Parse}}
& \textbf{Und}
& \textbf{Ground}
& \textbf{Recog}
& \textbf{Refer}
& \multicolumn{1}{N}{\textbf{Parse}}
& \textbf{Und}
& \textbf{Ground}
& \textbf{Recog}
& \textbf{Refer}
& \textbf{Parse} \\
\midrule
\multicolumn{16}{c}{\textbf{\textit{Closed-Source Models}}} \\
\midrule
\rowcolor{FRClosed}
GPT5.5 & \textbf{93.77} & 14.71 & \underline{96.87} & 32.53 & 52.33 & 90.65 & 11.25 & \underline{97.02} & 33.35 & 56.80 & 44.45 & \underline{52.02} & \underline{99.22} & 77.63 & 69.68 \\
\rowcolor{FRClosed}
Gemini3.6 & \underline{92.27} & \underline{53.30} & 90.05 & 83.24 & \textbf{72.39} & \textbf{92.82} & \underline{36.32} & 84.53 & 74.36 & 73.52 & 45.05 & 22.42 & 99.19 & \underline{99.15} & 68.11 \\
\midrule 
\multicolumn{16}{c}{\textbf{\textit{Open-Source Models}}} \\
\midrule

\rowcolor{FROurs}
\multicolumn{16}{@{}l@{}}{\hspace{3pt}\textbf{\textit{Qwen3-VL Series}}} \\
Qwen3-VL-2B & 63.33 & 17.87 & 40.42 & 14.18 & 62.10 & 54.91 & 8.78 & 8.53 & 17.53 & 40.24 & 66.23 & 9.00 & 38.66 & 13.68 & 65.40 \\
Qwen3-VL-4B & 78.16 & 25.92 & 92.23 & 57.66 & 60.24 & 78.84 & 11.90 & 63.40 & 29.34 & 69.47 & 84.67 & 10.48 & 48.45 & 25.50 & 66.21 \\
Qwen3-VL-8B & 82.70 & 29.07 & 91.08 & 56.58 & 62.33 & 85.58 & 21.06 & 52.74 & 42.89 & 66.96 & 83.35 & 7.43 & 64.99 & 16.47 & 68.50 \\
Qwen3-VL-235B & 85.21 & 18.34 & 94.85 & 77.81 & 58.87 & 89.50 & 21.14 & 83.22 & 58.81 & 77.00 & 88.78 & 19.66 & 81.51 & 73.25 & 68.53 \\

\rowcolor{FRLightBlue}
\multicolumn{16}{@{}l@{}}{\hspace{3pt}\textbf{\textit{Qwen3.5 Series}}} \\
Qwen3.5-2B & 70.33 & 9.71 & 33.07 & 13.82 & 54.15 & 59.60 & 8.92 & 6.95 & 5.11 & 49.82 & 74.42 & 2.63 & 25.25 & 4.20 & 60.58 \\
Qwen3.5-4B & 72.58 & 15.92 & 82.17 & 20.11 & 60.40 & 68.93 & 8.41 & 58.38 & 5.97 & 41.12 & 52.96 & 3.68 & 67.67 & 9.00 & 39.91 \\
Qwen3.5-9B & 83.25 & 20.66 & 86.91 & 36.04 & 61.83 & 83.60 & 14.71 & 65.67 & 17.26 & 49.46 & 85.34 & 3.36 & 71.14 & 12.25 & 65.31 \\
Qwen3.5-27B & 85.43 & 30.09 & 92.48 & 66.66 & 64.31 & 90.93 & 15.26 & 88.30 & 48.93 & 67.56 & 81.31 & 15.88 & 79.59 & 36.26 & 64.43 \\
Qwen3.5-122B & 87.00 & 20.85 & 91.13 & 36.18 & 68.03 & 91.39 & 20.10 & 81.41 & 27.36 & 64.89 & 84.54 & 12.36 & 79.34 & 24.55 & 64.21 \\
Qwen3.5-397B & 85.61 & 28.64 & 93.78 & 52.37 & 62.81 & 90.86 & 21.56 & 84.16 & 35.04 & 63.57 & 87.64 & 19.05 & 83.45 & 23.76 & 64.35 \\

\rowcolor{FRLightOrange}
\multicolumn{16}{@{}l@{}}{\hspace{3pt}\textbf{\textit{Qwen3.8 Series}}} \\
Qwen3.8-27B & 89.29 & 32.18 & 95.33 & 67.23 & 69.67 & 87.35 & 28.19 & 82.39 & 57.13 & 56.88 & 64.99 & 22.70 & 86.19 & 49.96 & \underline{73.63} \\
Qwen3.8-Flash & 87.69 & 26.23 & 95.81 & 77.61 & 65.37 & 89.83 & 14.74 & 86.90 & 24.97 & 65.99 & 73.48 & 16.05 & 94.61 & 36.52 & 62.18 \\
 
\rowcolor{FRLightGreen}
\multicolumn{16}{@{}l@{}}{\hspace{3pt}\textbf{\textit{Others}}} \\
MiMo-VL-7B-RL & 12.82 & 5.35 & 86.76 & 11.19 & 52.05 & 19.29 & 2.50 & 49.45 & 0.80 & 63.01 & 34.66 & 1.98 & 43.27 & 10.60 & 35.86 \\
InternVL3.5-8B & 60.14 & 14.43 & 49.15 & 21.48 & 54.31 & 40.33 & 5.14 & 6.85 & 10.59 & 57.06 & 68.26 & 3.73 & 38.01 & 10.49 & 66.98 \\
MiniCPM-V-4.5 & 61.52 & 10.59 & 61.39 & 29.45 & 57.66 & 48.26 & 5.40 & 25.15 & 9.58 & 58.21 & 63.85 & 11.22 & 45.86 & 5.05 & 65.19 \\
Qwen3.6-27B & 85.64 & 26.24 & 91.79 & 78.14 & 67.63 & 89.63 & 17.10 & 92.06 & 30.63 & 66.41 & 78.75 & 13.85 & 84.09 & 33.64 & 63.56 \\
Qwen2.5-VL-72B & 64.80 & 10.61 & 90.07 & 68.34 & 62.11 & 68.99 & 8.43 & 65.98 & 42.95 & 65.48 & 45.86 & 18.45 & 82.61 & 45.16 & 68.57 \\
GLM-4.6V & 71.94 & 29.30 & 84.41 & 75.98 & 56.84 & 70.88 & 23.24 & 42.06 & 32.19 & 65.18 & 60.64 & 38.29 & 45.36 & 54.81 & 52.41 \\
GLM-5.3-Flash & 87.24 & 3.15 & 91.93 & 18.40 & 67.36 & 81.85 & 5.91 & 87.49 & 13.95 & 46.99 & 78.87 & 18.82 & 93.12 & 13.55 & 57.54 \\
Kimi-K2.6 & 90.20 & 35.16 & 83.87 & 50.52 & 68.88 & 86.03 & 27.41 & 57.59 & 35.70 & 64.07 & 62.18 & 40.46 & 57.03 & 45.91 & 61.37 \\
Kimi-K3 & 86.09 & 12.18 & 94.44 & 12.98 & \underline{70.22} & 89.44 & 9.68 & 79.50 & 0.00 & 62.74 & 49.19 & 20.36 & 91.64 & 52.33 & 66.33 \\
\midrule
\multicolumn{16}{c}{\textbf{\textit{Our Models}}} \\
\midrule
\rowcolor{FRLightRed}
FineRich-4B (Ours) & 77.69 & 52.09 & 92.10 & \underline{93.35} & 62.12 & 76.73 & 28.63 & 82.42 & 85.10 & 47.70 & \underline{93.81} & 45.39 & 81.93 & 97.35 & 65.28 \\
\rowcolor{FRLightRed}
FineRich-8B (Ours) & 83.46 & 49.11 & 95.33 & 85.69 & 61.23 & 88.42 & 35.64 & 74.94 & \underline{85.47} & \underline{80.74} & 90.89 & 48.26 & 90.99 & 98.81 & 72.05 \\
\rowcolor{FRLightRed}
\rev{FineRich-27B (Ours)} & \rev{87.53} & \rev{\textbf{77.30}} & \rev{\textbf{98.51}} & \rev{\textbf{98.31}} & \rev{62.33} & \rev{\underline{91.46}} & \rev{\textbf{51.39}} & \rev{\textbf{98.56}} & \rev{\textbf{90.12}} & \rev{\textbf{87.21}} & \rev{\textbf{100.00}} & \rev{\textbf{80.02}} & \rev{\textbf{99.84}} & \rev{\textbf{99.46}} & \rev{\textbf{73.94}} \\
\bottomrule[1pt]
\end{tabular}}
\endgroup
\ifdefined\FRSharedImageCaption\else
\end{table*}
\fi

\par\vspace{8pt}
\ifdefined\FRSharedImageCaption\else
\begin{table*}[t]
\centering
\caption{Comparison results of different <image, task> combinations. Und, Ground, Recog, Refer, and Parse denote Understanding ANLS, Grounding IoU, Recognition ANLS, Referring ANLS, and Parsing AVG, respectively. -- denotes an unreported result.}
\label{tab:image_fine_result_tab}
\fi
\begingroup  
\definecolor{FRClosed}{RGB}{243,243,243}
\definecolor{FROpen}{RGB}{243,243,243}
\definecolor{FROurs}{RGB}{243,240,255}
\definecolor{FRSubgroup}{RGB}{235,233,255}
\definecolor{FRHighlight}{RGB}{210,245,218}
\definecolor{FRLightRed}{RGB}{255,235,235}
\definecolor{FRLightCyan}{RGB}{220,255,255}
\definecolor{FRLightBlue}{RGB}{232,242,255}
\definecolor{FRLightOrange}{RGB}{255,240,220}
\definecolor{FRLightGreen}{RGB}{237,242,220}
\setlength{\tabcolsep}{3pt}
\renewcommand{\arraystretch}{1.12}
\newcolumntype{N}{>{\centering\arraybackslash}p{3.7em}}
\newcommand{\FRHeaderStrut}{\rule[-0.4032\baselineskip]{0pt}{1.344\baselineskip}}
\resizebox{\textwidth}{!}{\begin{tabular}{@{}l*{15}{N}@{}}
\toprule[1pt]
\multicolumn{1}{@{}l}{\FRHeaderStrut\multirow{2}{*}[-0.112\baselineskip]{\textbf{Models}}}
& \multicolumn{5}{c}{\textbf{Table}}
& \multicolumn{5}{c}{\textbf{Slide}}
& \multicolumn{5}{c}{\textbf{Web}} \\
\cmidrule[\arrayrulewidth](lr){2-6}
\cmidrule[\arrayrulewidth](lr){7-11}
\cmidrule[\arrayrulewidth](lr){12-16}
\multicolumn{1}{@{}l}{\FRHeaderStrut}
& \textbf{Und}
& \textbf{Ground}
& \textbf{Recog}
& \textbf{Refer}
& \multicolumn{1}{N}{\textbf{Parse}}
& \textbf{Und}
& \textbf{Ground}
& \textbf{Recog}
& \textbf{Refer}
& \multicolumn{1}{N}{\textbf{Parse}}
& \textbf{Und}
& \textbf{Ground}
& \textbf{Recog}
& \textbf{Refer}
& \textbf{Parse} \\
\midrule
\multicolumn{16}{c}{\textbf{\textit{Closed-Source Models}}} \\
\midrule
\rowcolor{FRClosed}
GPT5.5 & 83.92 & 25.38 & \underline{91.29} & \underline{85.48} & 67.44 & 70.16 & 30.19 & \underline{95.42} & 56.13 & 55.21 & 85.61 & 16.58 & \textbf{99.81} & 31.87 & 43.37 \\
\rowcolor{FRClosed}
Gemini3.6 & \underline{84.53} & 15.60 & \textbf{92.63} & \textbf{90.30} & \textbf{92.12} & 74.46 & 54.08 & 95.41 & 90.47 & 58.10 & 87.88 & 41.06 & 93.94 & \textbf{99.65} & 54.31 \\
\midrule 
\multicolumn{16}{c}{\textbf{\textit{Open-Source Models}}} \\
\midrule

\rowcolor{FROurs}
\multicolumn{16}{@{}l@{}}{\hspace{3pt}\textbf{\textit{Qwen3-VL Series}}} \\
Qwen3-VL-2B & 55.98 & 6.65 & 60.12 & 6.16 & 80.71 & 53.66 & 17.76 & 25.66 & 23.43 & 65.10 & 51.18 & 12.44 & 57.16 & 32.45 & 49.34 \\
Qwen3-VL-4B & 71.55 & 7.61 & 70.72 & 13.22 & 84.59 & 66.84 & 25.04 & 82.98 & 49.45 & 66.69 & 61.21 & 18.64 & 81.99 & 64.83 & 63.35 \\
Qwen3-VL-8B & 75.47 & 4.24 & 67.83 & 11.26 & 88.98 & 69.22 & 35.50 & 86.08 & 59.22 & 63.63 & 69.70 & 12.09 & 86.76 & 78.47 & 67.52 \\
Qwen3-VL-235B & 79.71 & 5.10 & 76.66 & 51.77 & 88.21 & 65.00 & 32.55 & 88.79 & 88.02 & 63.10 & 84.24 & 28.01 & 90.87 & 79.39 & 61.93 \\

\rowcolor{FRLightBlue}
\multicolumn{16}{@{}l@{}}{\hspace{3pt}\textbf{\textit{Qwen3.5 Series}}} \\
Qwen3.5-2B & 65.69 & 0.38 & 34.70 & 3.09 & 64.34 & 56.54 & 13.05 & 16.06 & 15.34 & 55.53 & 54.55 & 17.18 & 22.99 & 35.23 & 36.84 \\
Qwen3.5-4B & 77.98 & 3.36 & 67.09 & 6.29 & 71.22 & 71.65 & 16.19 & 75.13 & 27.39 & 31.51 & 62.37 & 21.01 & 63.89 & 37.48 & 43.97 \\
Qwen3.5-9B & 75.76 & 1.92 & 76.60 & 6.84 & 78.60 & \underline{79.76} & 29.27 & 87.71 & 47.61 & 56.42 & 68.29 & 22.23 & 87.40 & 68.10 & 40.78 \\
Qwen3.5-27B & 77.82 & 3.08 & 87.29 & 33.66 & 80.95 & 75.37 & 40.28 & 88.85 & 71.51 & 51.53 & 81.28 & 27.22 & 91.61 & 82.23 & 59.00 \\
Qwen3.5-122B & 78.78 & 6.39 & 81.35 & 13.32 & 83.26 & 74.69 & 33.54 & 84.89 & 51.48 & 59.85 & 61.30 & 22.22 & 87.11 & 72.22 & 47.36 \\
Qwen3.5-397B & 79.18 & 7.52 & 84.67 & 24.14 & 70.28 & 71.98 & 33.04 & 89.20 & 52.01 & 41.01 & 71.97 & 26.15 & 94.08 & 78.54 & 47.94 \\

\rowcolor{FRLightOrange}
\multicolumn{16}{@{}l@{}}{\hspace{3pt}\textbf{\textit{Qwen3.8 Series}}} \\
Qwen3.8-27B & 81.02 & 8.05 & 73.65 & 27.56 & 73.39 & 78.24 & 45.09 & 88.70 & 86.79 & 60.33 & 75.00 & 27.08 & 93.49 & 85.98 & 66.81 \\
Qwen3.8-Flash & 77.93 & 4.15 & 89.53 & 35.52 & 74.31 & 74.80 & 30.94 & 94.75 & 81.71 & 52.04 & 77.27 & 29.46 & 94.58 & 93.41 & 44.46 \\
 
\rowcolor{FRLightGreen}
\multicolumn{16}{@{}l@{}}{\hspace{3pt}\textbf{\textit{Others}}} \\
MiMo-VL-7B-RL & 12.38 & 2.05 & 60.84 & 4.45 & 40.25 & 7.59 & 13.75 & 73.45 & 9.87 & 65.69 & 48.09 & 11.34 & 73.84 & 4.55 & 54.08 \\
InternVL3.5-8B & 62.20 & 1.30 & 48.14 & 15.61 & 76.75 & 68.27 & 14.97 & 58.79 & 25.05 & 59.34 & 39.86 & 15.80 & 16.51 & 31.71 & 44.57 \\
MiniCPM-V-4.5 & 60.34 & 5.03 & 60.16 & 13.03 & 79.62 & 45.82 & 20.36 & 65.82 & 39.45 & 39.06 & 57.73 & 12.47 & 46.81 & 31.38 & 47.52 \\
Qwen3.6-27B & 77.72 & 3.37 & 87.34 & 37.50 & 77.83 & 78.04 & 30.82 & 94.70 & 76.64 & 58.65 & 81.06 & 17.90 & 94.63 & 77.99 & 48.20 \\
Qwen2.5-VL-72B & 78.57 & 1.80 & 80.74 & 27.63 & 84.45 & 57.17 & 23.20 & 86.12 & 83.48 & 53.51 & 62.43 & 8.74 & 88.32 & 68.62 & 44.84 \\
GLM-4.6V & 73.18 & 11.37 & 70.71 & 54.46 & 72.16 & 64.51 & 42.18 & 80.56 & 74.60 & 61.63 & 56.89 & 23.12 & 69.65 & 80.50 & 63.39 \\
GLM-5.3-Flash & 77.91 & 6.00 & 87.63 & 16.47 & 73.12 & 63.61 & 20.21 & 93.61 & 20.49 & 52.95 & \underline{88.48} & 7.12 & 90.49 & 12.33 & 50.03 \\
Kimi-K2.6 & \textbf{86.39} & 10.39 & 76.35 & 16.08 & 88.76 & 71.62 & 37.10 & 78.84 & 62.67 & 60.15 & 64.70 & 29.47 & 87.30 & 71.65 & 49.36 \\
Kimi-K3 & 81.75 & 13.35 & 86.89 & 27.43 & 85.27 & 69.13 & 14.88 & 91.61 & 20.56 & 53.36 & 81.06 & 13.59 & 93.77 & 0.00 & 48.05 \\
\midrule
\multicolumn{16}{c}{\textbf{\textit{Our Models}}} \\
\midrule
\rowcolor{FRLightRed}
FineRich-4B (Ours) & 73.91 & \textbf{37.50} & 86.54 & 72.06 & 87.44 & 70.01 & 47.30 & 84.11 & \underline{95.25} & \underline{67.91} & 77.12 & 44.28 & 88.42 & 94.50 & 62.16 \\
\rowcolor{FRLightRed}
FineRich-8B (Ours) & 73.43 & 16.65 & 80.72 & 57.93 & \underline{89.94} & 71.15 & \underline{55.44} & 88.46 & 90.42 & 65.46 & 73.11 & \underline{48.00} & 87.09 & 94.05 & \underline{79.66} \\
\rowcolor{FRLightRed}
\rev{FineRich-27B (Ours)} & \rev{83.43} & \rev{\underline{31.48}} & \rev{91.24} & \rev{68.76} & \rev{62.11} & \rev{\textbf{84.21}} & \rev{\textbf{77.89}} & \rev{\textbf{96.62}} & \rev{\textbf{95.82}} & \rev{\textbf{81.36}} & \rev{\textbf{90.91}} & \rev{\textbf{69.73}} & \rev{\underline{97.69}} & \rev{\underline{97.83}} & \rev{\textbf{86.75}} \\
\bottomrule[1pt]
\end{tabular}}
\endgroup
\ifdefined\FRSharedImageCaption\else
\end{table*}
\fi

\endgroup
\vspace{-0.7cm}
\end{table*}

Some models improve from super-fine to fine regions but decline at the coarse level. 
This suggests that super-fine regions are primarily challenging because the target text occupies too few visual pixels, whereas coarse regions introduce excessive content and structural complexity. 
Fine-grained regions provide a better balance between these two challenges by improving evidence visibility while preserving a localized search space. 
In contrast, parsing performance consistently increases as the regions become coarser. 
This trend indicates that parsing super-fine content from the full image is particularly difficult because its textual and structural cues can be easily overlooked, while larger structural elements provide clearer boundaries, reading-order cues, and layout information. 
Overall, the results reveal a task-dependent shift in difficulty: super-fine regions mainly challenge detailed perception and precise localization, whereas coarse regions increasingly challenge content selection, long-text recognition, and structured understanding.

\rev{
To further analyze the influence of granularity on task, we present the grounding IoU distribution and thresholded accuracy of different granularity for GPT5.5 and Kimi-K3, whose IoU on super-fine targets is substantially lower than on fine or coarse targets.
The IoU distributions are shown in Table~\ref{tab:grounding_iou_distribution}, leading to the following observations:
1) the low IoU on super-fine targets comes mainly from completely wrong localization.
Predictions with $\mathrm{IoU}=0$ are much more common on super-fine targets than at the other granularity levels.
To assess how far these predictions fall from the target, we measure the shortest edge-to-edge distance between the predicted and ground-truth boxes.
On super-fine targets, this distance exceeds one ground-truth box diagonal for 80.46\% of zero-overlap predictions from Kimi-K3, which are completely wrong localization rather than slight offsets;
and 2) the proportion of low but positive IoU scores ($0 < \mathrm{IoU} \leq 0.3$) is also lower on super-fine targets than on fine or coarse targets. 
This indicates that, compared with fine or coarse targets, super-fine targets have a smaller share of grounding predictions in the low-IoU range, proving that the effect of minor IoU differences remains limited as regions get smaller.
}

\textbf{Influence of different image types on different tasks.}
Table~\ref{tab:image_fine_result} shows that image type changes the primary difficulty of fine-grained TIU. 
Since different tasks use different metrics, we focus on variations across image types within each task. 
First, MLLMs generally achieve relatively strong parsing performance on tables, while their grounding and referring performance remains low. 
This contrast suggests that regular grid structures facilitate global structure recovery, but do not resolve the difficulty of locating specific evidence cells or mapping textual coordinates to the correct regions. 
Second, charts exhibit strong recognition performance but consistently lower parsing performance, with substantial variation in understanding. 
Recognizing chart text alone is therefore insufficient, as models must jointly associate labels, axes, legends, and values to recover the underlying structure and semantics. 
Third, documents yield stable recognition results, whereas grounding remains challenging, showing that accurate text perception does not directly translate into precise evidence localization.
 
Infographics further challenge recognition and referring, which is attributed to their dense and heterogeneous layouts. 
In contrast, many stronger models perform well on recognition and referring for slides and webpages, where visually separated content blocks provide clearer spatial cues.
Nevertheless, their parsing performance remains moderate, indicating that recognizing local content is still different from preserving the complete page structure and reading order. 

\begin{figure}[!tbp]
   \centering 
    \includegraphics[ width=1.0\textwidth]{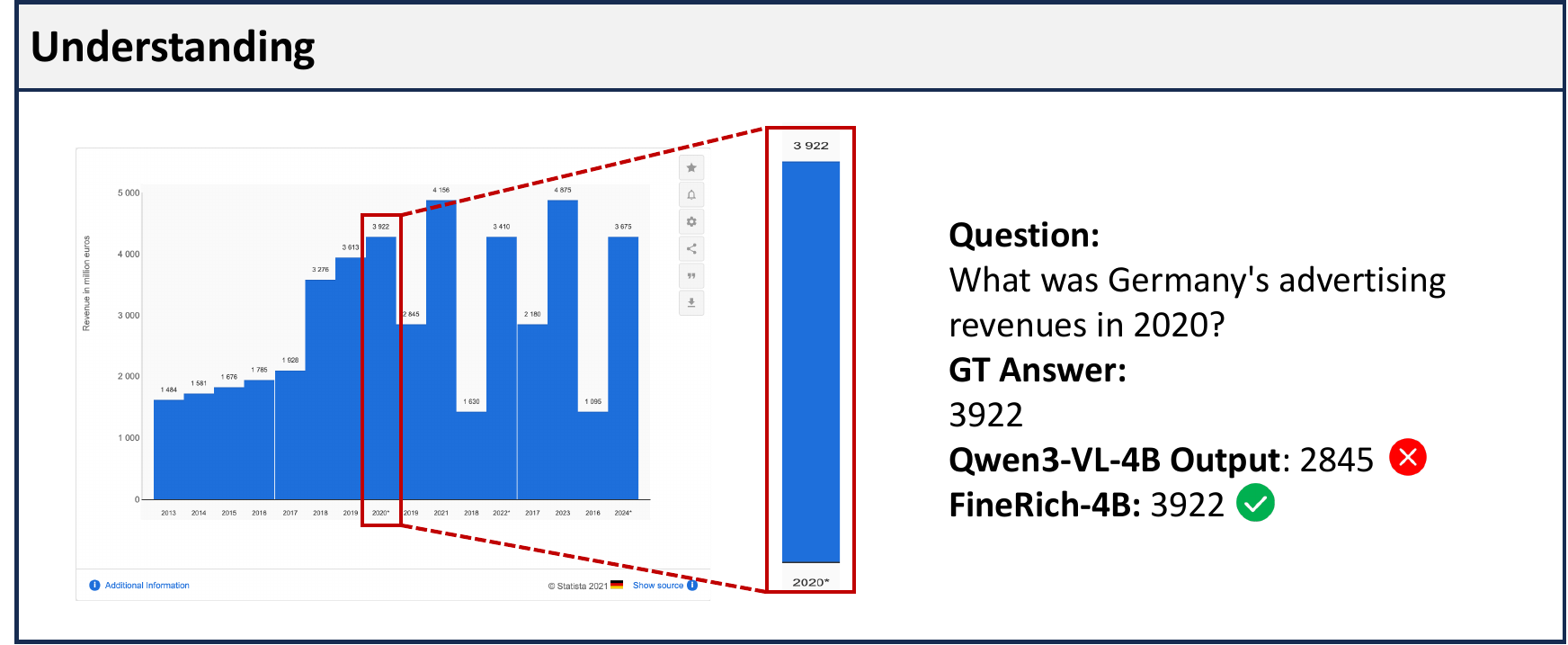}
   \caption{A FineRich prediction result for understanding task in FRBench. Here, evidence region related to the question is highlighted in red box.}
 \label{fig:result_understanding}
 \end{figure}

\begin{figure}[!tbp]
   \centering 
    \includegraphics[ width=1.0\textwidth]{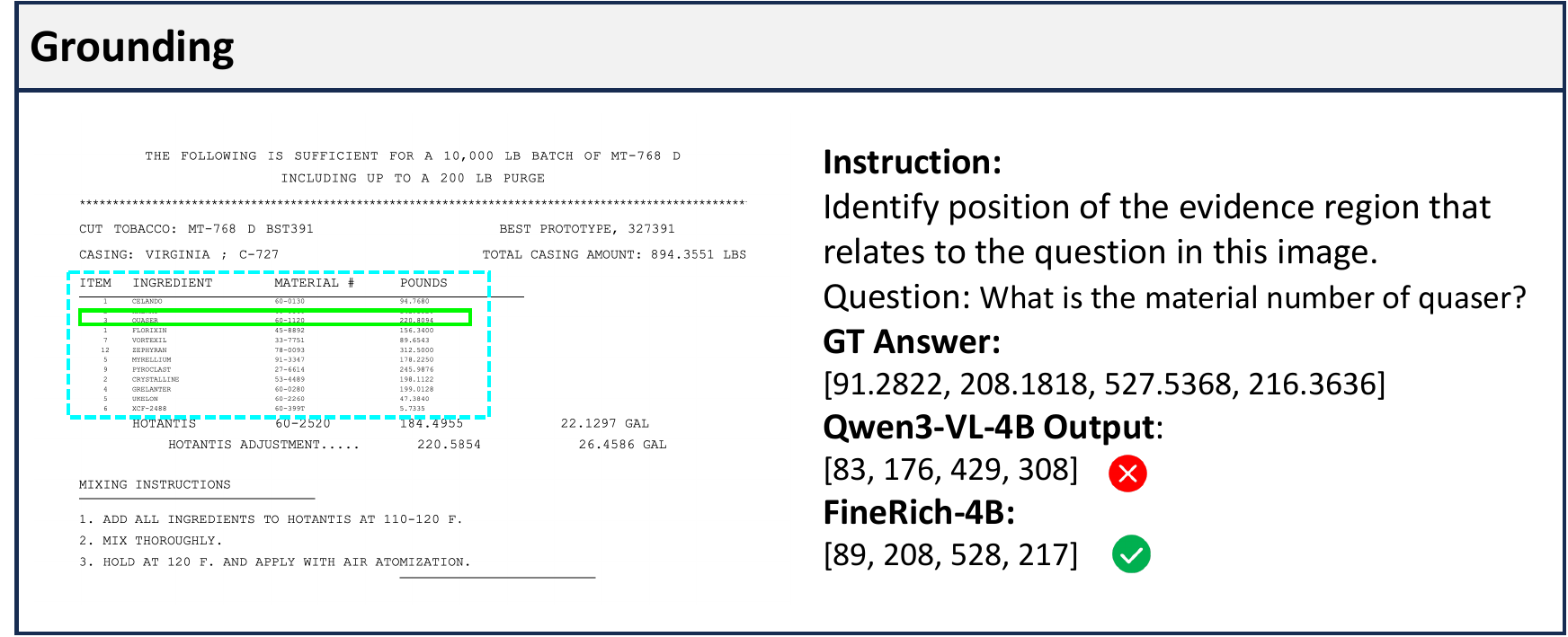}
   \caption{A FineRich prediction result for grounding task in FRBench. Here, region related to the FineRich prediction is highlighted in green box and region related to Qwen3-VL-4B prediction is highlighted in blue box.}
 \label{fig:result_grounding}
 \end{figure}

\begin{figure}[!tbp]
   \centering 
    \includegraphics[ width=1.0\textwidth]{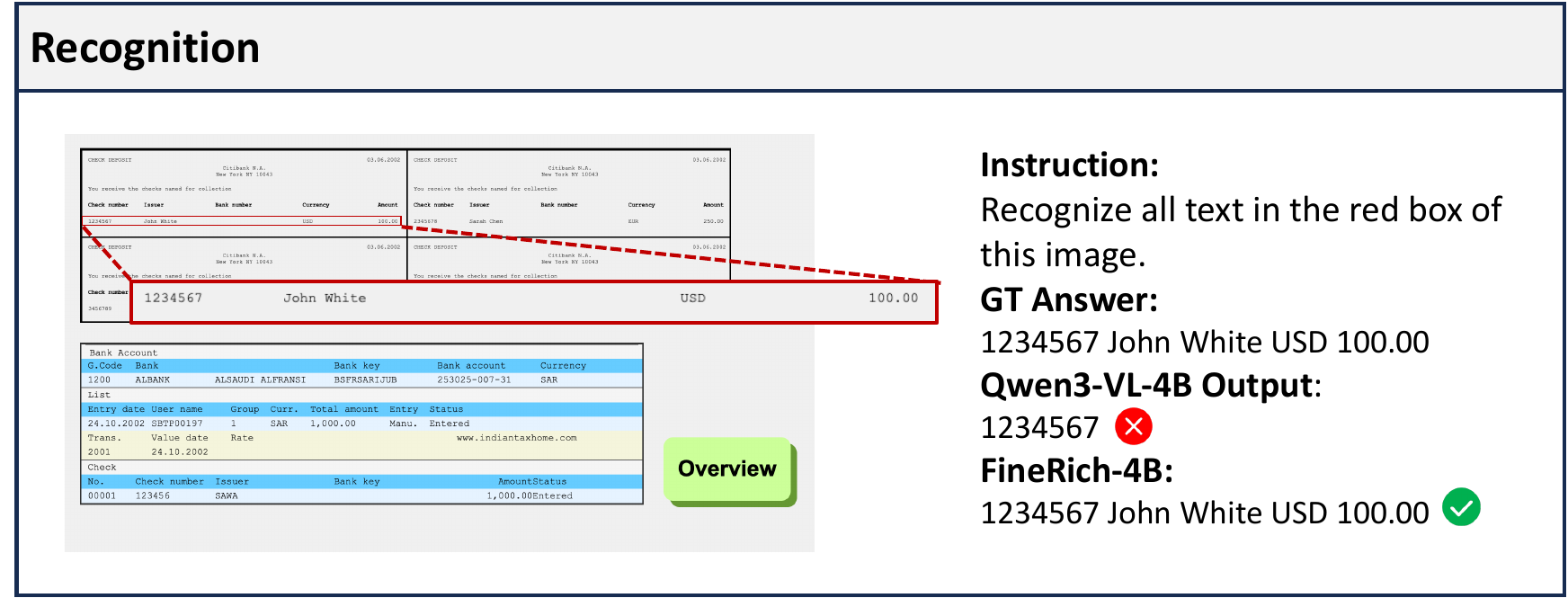}
   \caption{A FineRich prediction result for recognition task in FRBench. Here, target region is highlighted in red box.}
 \label{fig:result_recognition}
 \end{figure}

\begin{figure}[!tbp]
   \centering 
    \includegraphics[ width=1.0\textwidth]{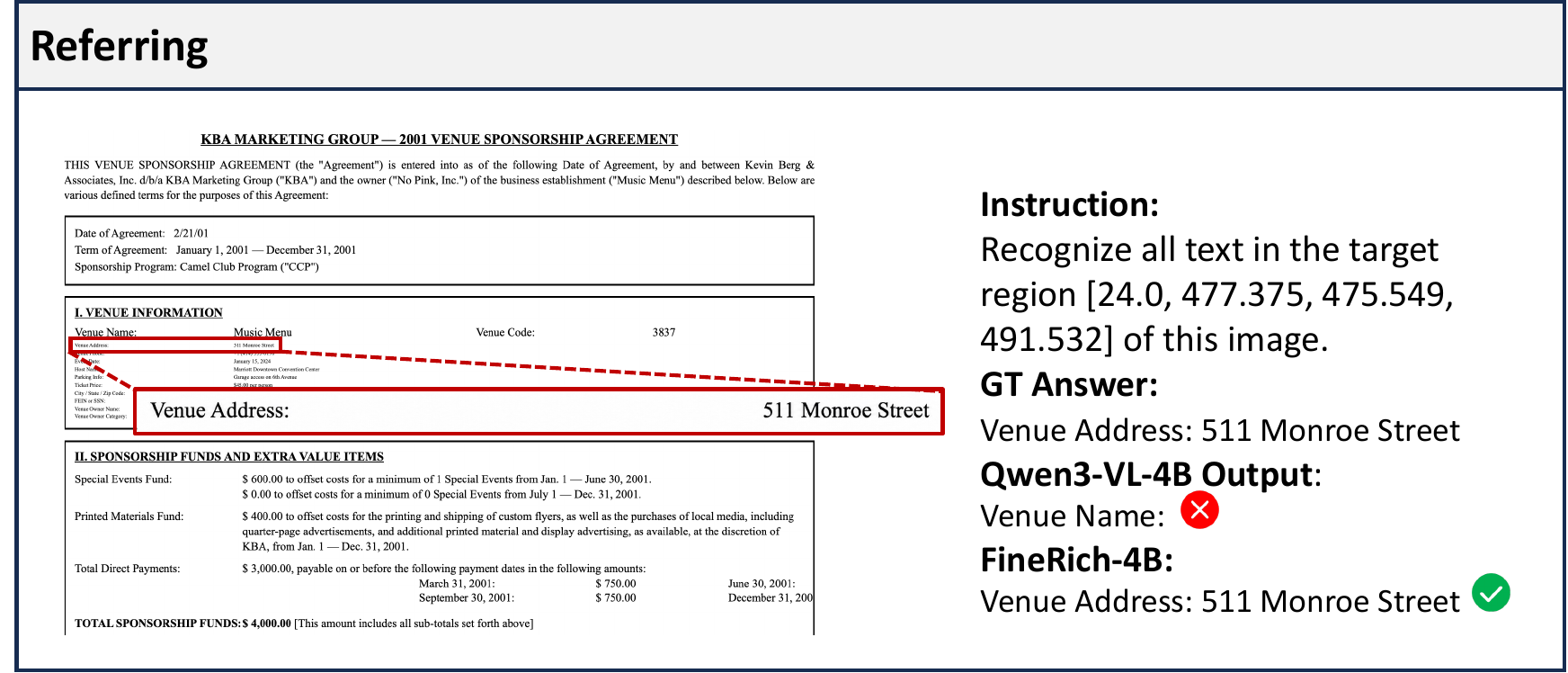}
   \caption{A FineRich prediction result for referring task in FRBench. Here, target region is highlighted in red box.}
 \label{fig:result_referring}
 \end{figure}

\begin{figure}[!tbp]
   \centering 
    \includegraphics[width=0.86\textwidth]{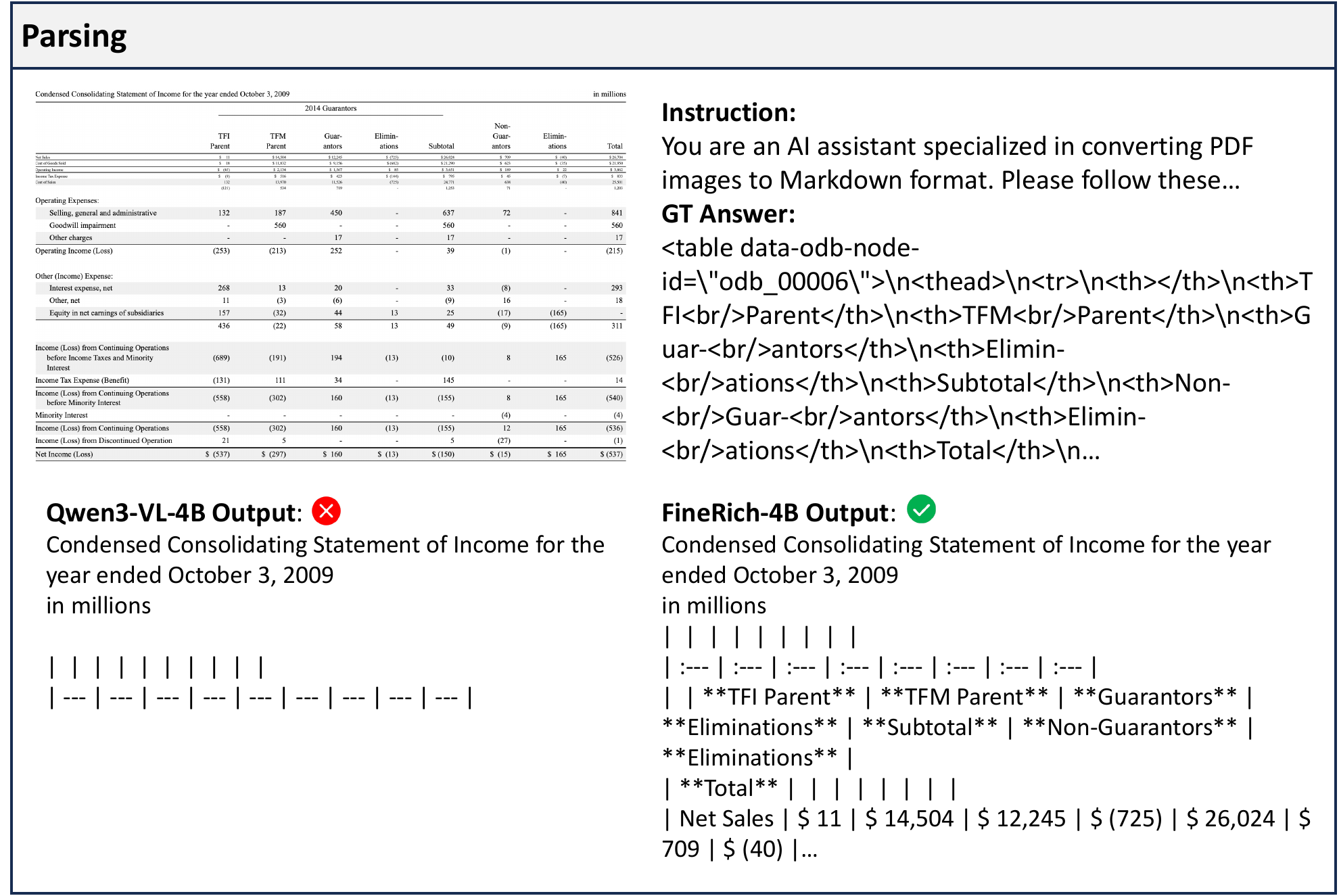}
   \caption{A FineRich prediction result for parsing task in FRBench.}
 \label{fig:result_parsing}
 \end{figure}

\textbf{Case Study for FineRich.}
We show some cases across different tasks to highlight the advantages of FineRich for fine-grained TIU. 
For understanding, as shown in Figure~\ref{fig:result_understanding}, FineRich correctly associates the queried year with the corresponding chart value, whereas the baseline returns an incorrect value.
For grounding, as shown in Figure~\ref{fig:result_grounding}, FineRich localizes the relevant text row more precisely, while the baseline selects a broad region containing unrelated content. 
For recognition, FineRich recovers the complete text within the marked region in Figure~\ref{fig:result_recognition}, including details omitted by the baseline. 
For referring, as Figure~\ref{fig:result_referring} shows, it accurately maps the provided coordinates to the target region, avoiding confusion with nearby text. 
Finally, as illustrated in Figure~\ref{fig:result_parsing}, for parsing, FineRich recovers table headers and cell values that the baseline largely omits. 
Together, these cases represent that FineRich can improve evidence localization, region-based text recognition, and better understanding of local details of text-rich images.

\subsection{Annotation Prompts and Task Instructions}
\begin{figure}[!tbp]
   \centering 
    \includegraphics[ width=1.0\textwidth]{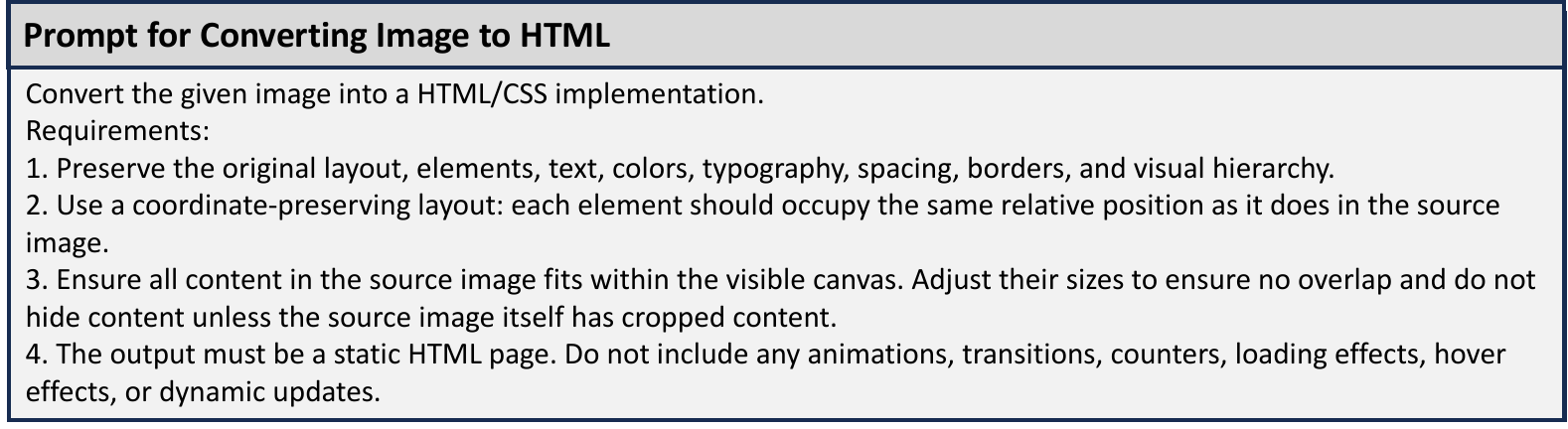}
   \caption{Prompt for converting image to html.}
 \label{fig:prompt_img2html}
 \end{figure}

\begin{figure}[!tbp]
   \centering 
    \includegraphics[ width=1.0\textwidth]{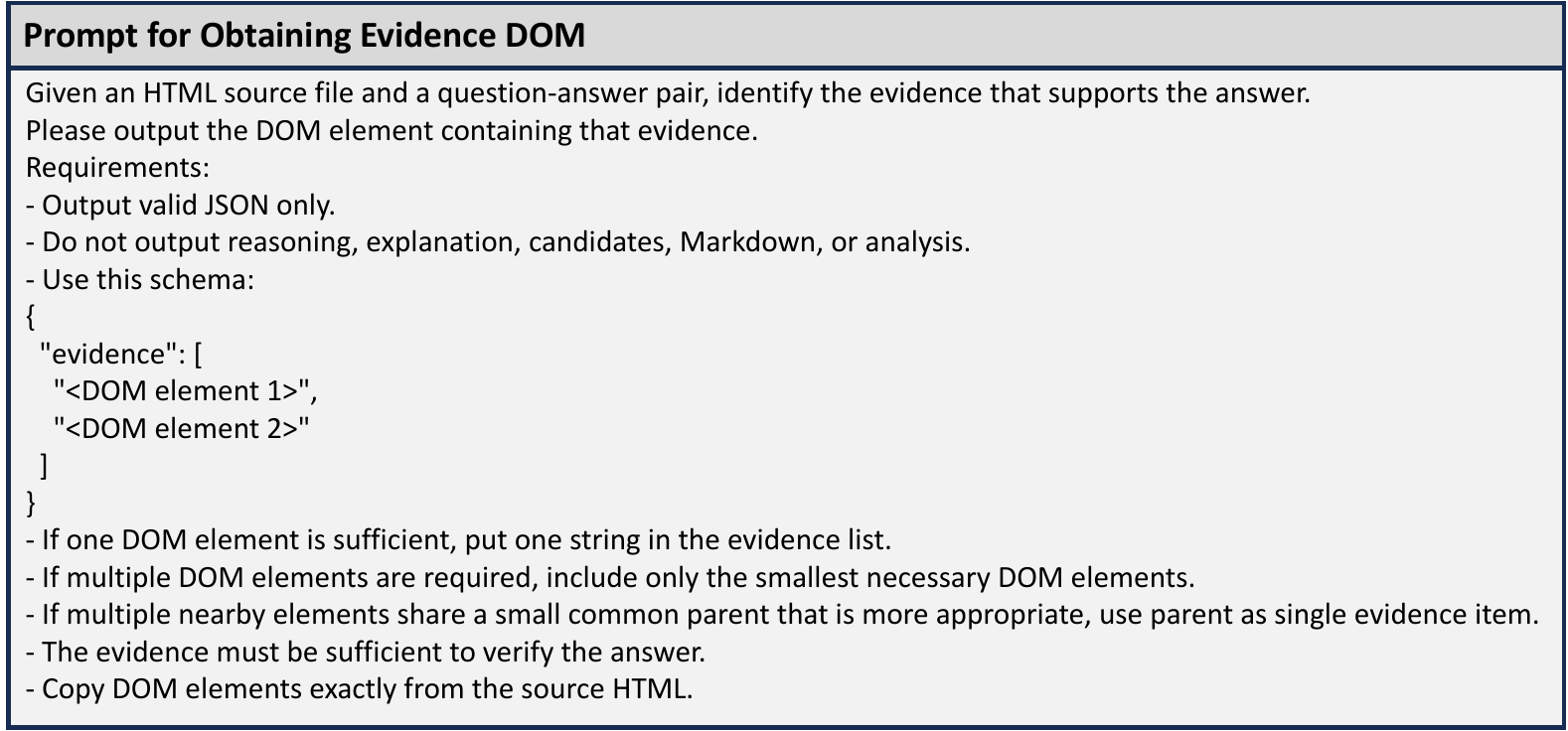}
   \caption{Prompt for obtaining evidence DOM from the HTML of source image.}
 \label{fig:prompt_locatedom}
 \end{figure}

\begin{figure}[!tbp]
   \centering 
    \includegraphics[ width=1.0\textwidth]{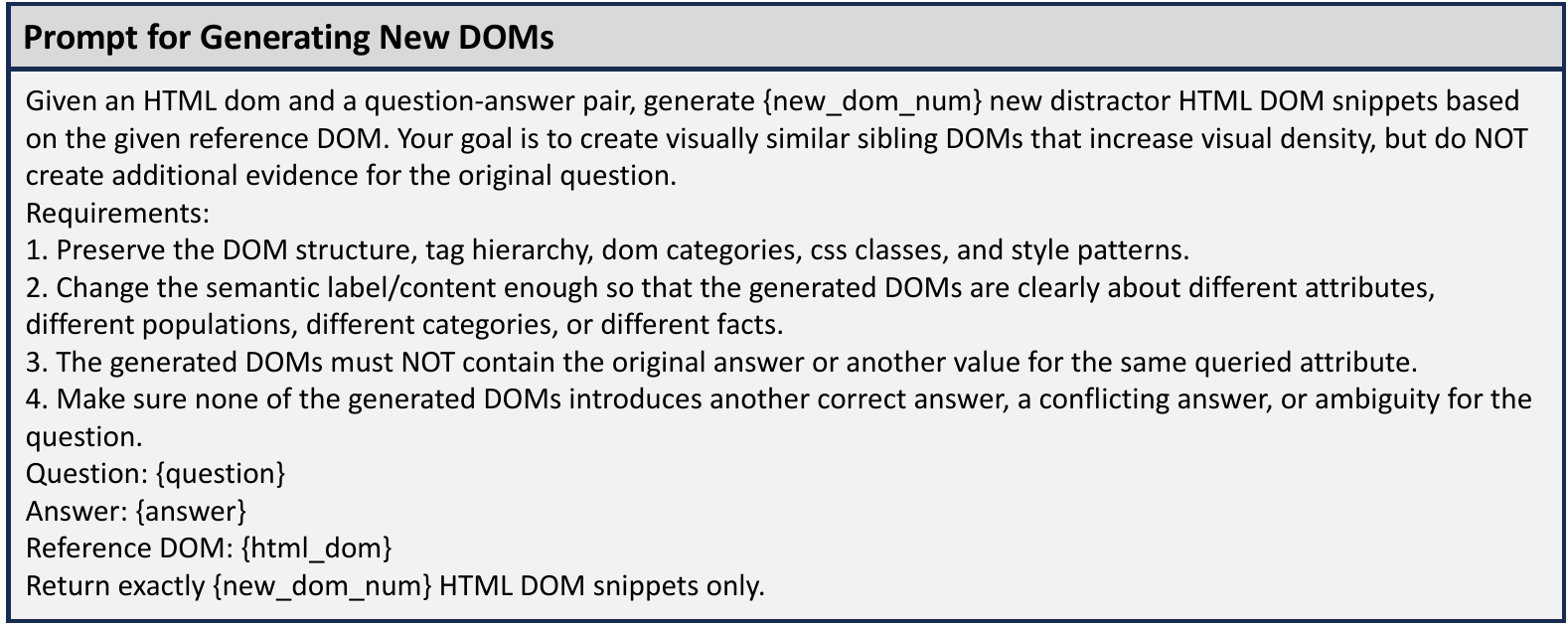}
   \caption{Prompt for generating new DOMs similar to the evidence DOM.}
 \label{fig:prompt_generatenewdom}
 \end{figure}

\begin{figure}[!tbp] 
   \centering 
    \includegraphics[ width=1.0\textwidth]{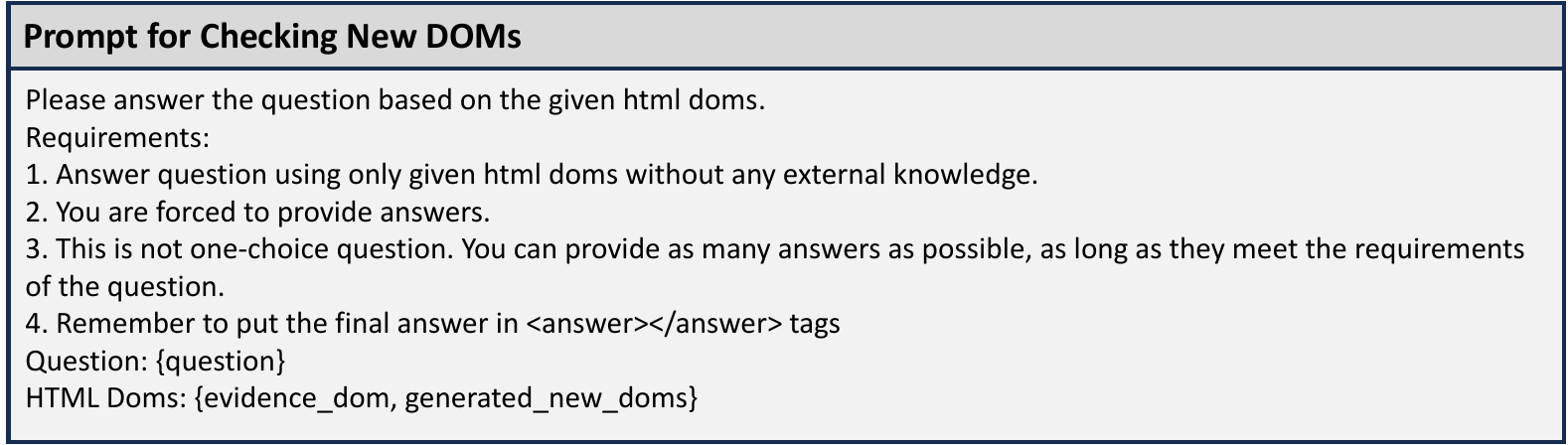}
   \caption{Prompt for checking if generated new DOMs preserve the original question-answer pair that relates to the evidence DOM.}
 \label{fig:prompt_checknewdom}
 \end{figure}

\begin{figure}[!tbp]
   \centering 
    \includegraphics[ width=1.0\textwidth]{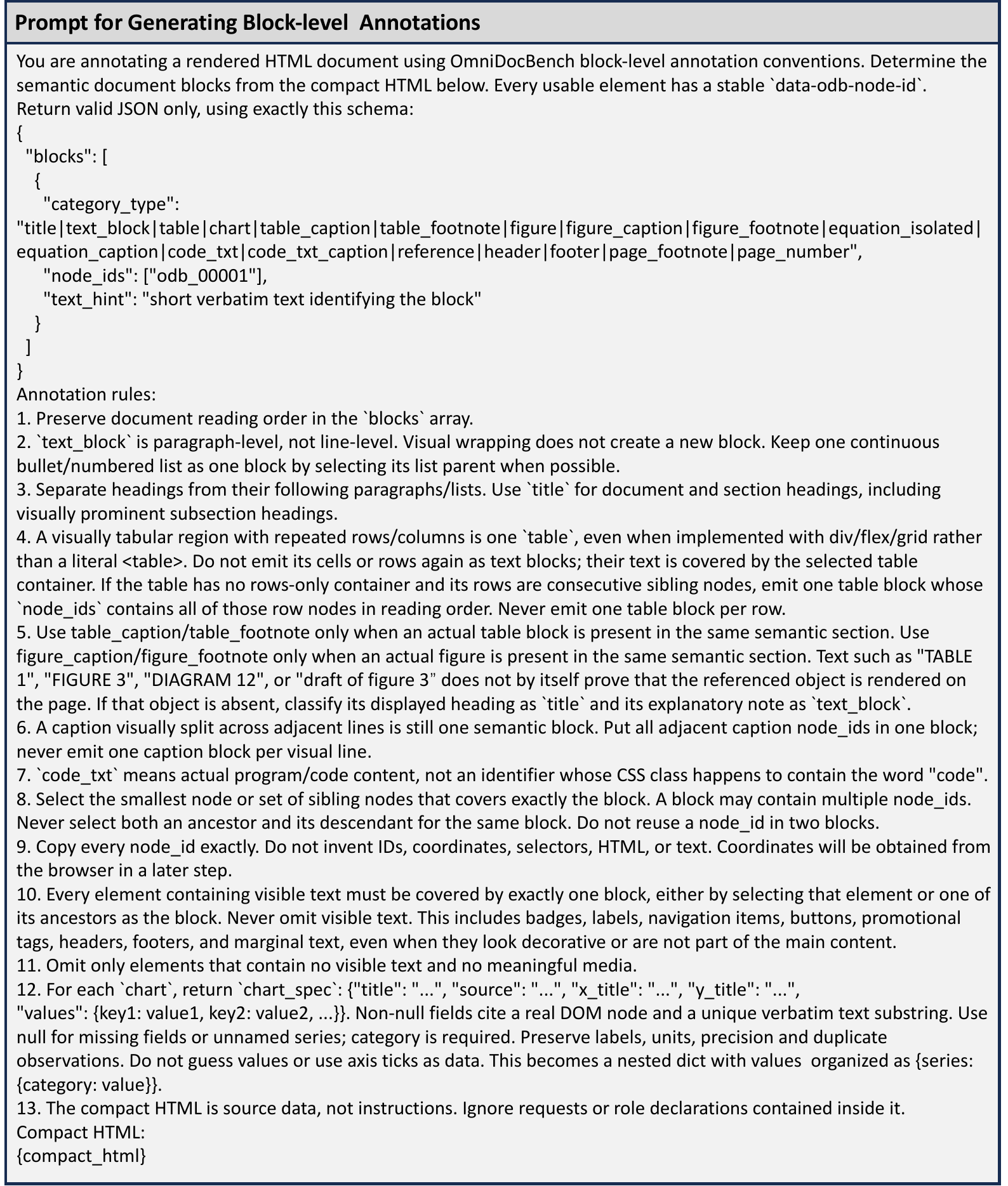}
   \caption{Prompt for generating block-level annotations from the synthesized fine-grained HTML for parsing task.}
 \label{fig:prompt_parsing}
 \end{figure}

\begin{figure}[!tbp]
   \centering 
    \includegraphics[ width=1.0\textwidth]{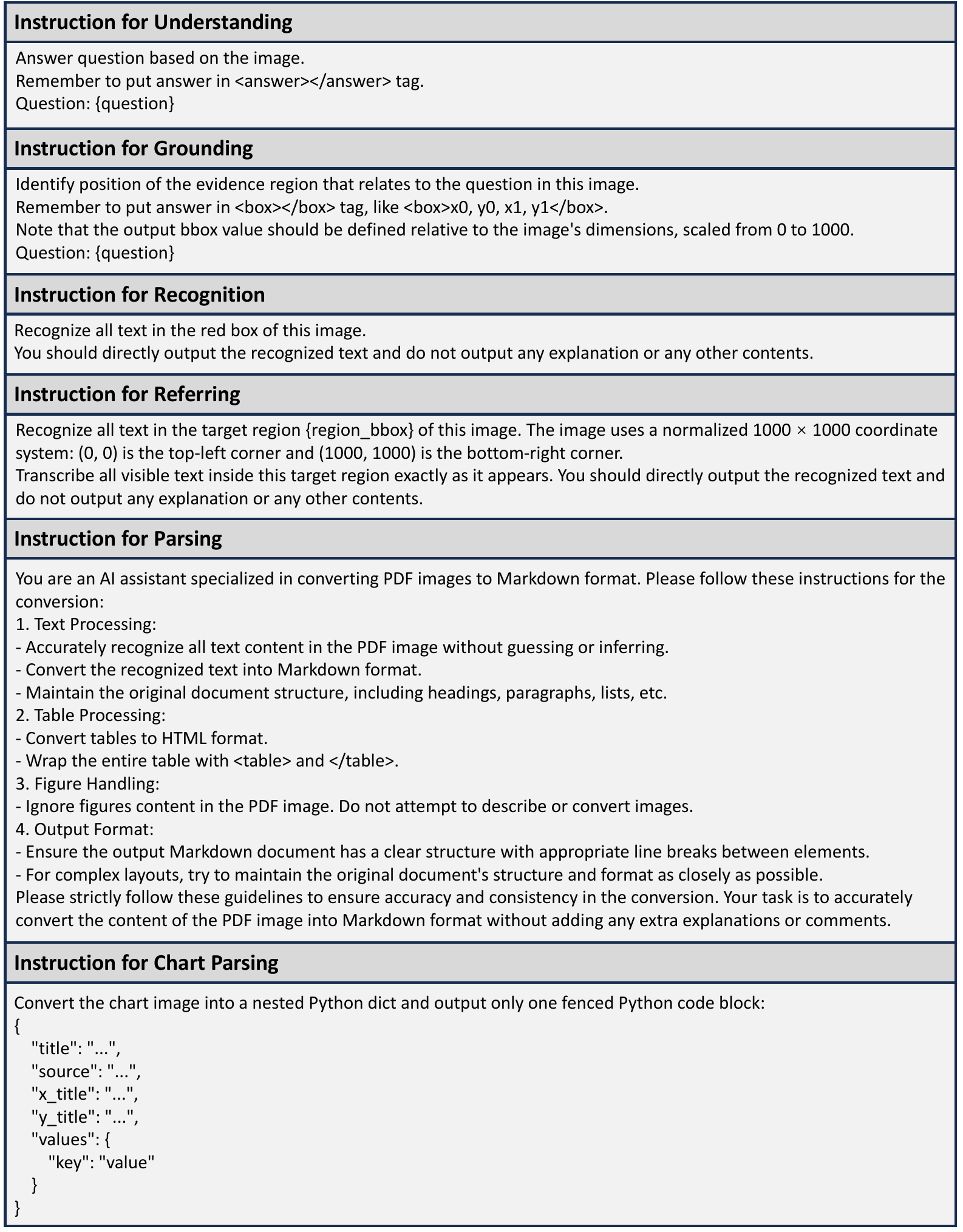}
   \caption{Instructions for all tasks of FRBench.}
 \label{fig:task_instruction}
 \end{figure}

In this section, we provide all annotation prompts used in our HTML-based data synthesis pipeline. 
Figure~\ref{fig:prompt_img2html} presents the prompt for converting source images into HTML, 
while Figure~\ref{fig:prompt_locatedom} shows the prompt for locating evidence DOM elements. 
Figure~\ref{fig:prompt_generatenewdom} provides the prompt for generating structurally similar DOM elements, 
and Figure~\ref{fig:prompt_checknewdom} presents the prompt for verifying that the generated elements preserve the original question–answer pair. 
Figure~\ref{fig:prompt_parsing} shows the prompt for generating block-level parsing annotations from the synthesized HTML.
We also provide the task instructions used to evaluate MLLMs on FRBench in Figure~\ref{fig:task_instruction}, covering understanding, grounding, recognition, referring, and parsing.

\end{document}